\pdfoutput=1
\documentclass[10pt,twocolumn,letterpaper]{article}

\usepackage[pagenumbers]{cvpr}
\def\confName{CVPR}
\def\confYear{2027}

\usepackage{amsmath,amsfonts,bm}

\usepackage[utf8]{inputenc}
\usepackage[T1]{fontenc}
\usepackage{microtype}
\usepackage{xcolor}
\usepackage{colortbl}
\usepackage{url}
\usepackage{graphicx}
\usepackage{booktabs}
\usepackage{multirow}
\makeatletter
\let\arxiv@kernel@outputdblcol\@outputdblcol
\let\arxiv@kernel@specialoutput\@specialoutput
\newtoks\arxiv@kernel@output \arxiv@kernel@output=\output
\makeatother
\usepackage{cuted}
\makeatletter
\let\arxiv@kernel@addtocurcol\@addtocurcol
\usepackage{flafter}
\let\arxiv@flafter@addtocurcol\@addtocurcol
\let\@addtocurcol\arxiv@kernel@addtocurcol
\makeatother
\usepackage{placeins} %

\makeatletter
\renewcommand{\paragraph}{\@startsection{paragraph}{4}{\z@}
  {0.5em}{-1em}{\normalfont\normalsize\bfseries}}
\makeatother

\definecolor{cvprblue}{rgb}{0.21,0.49,0.74}
\usepackage[pagebackref,breaklinks,colorlinks,allcolors=cvprblue]{hyperref}

\newcommand{\modelname}{MAGE}
\newcommand{\modelfullname}{Metric Agentic Geometry Estimation}

\makeatletter
\let\supp@l@subsection\l@subsection
\renewcommand*\l@subsection[2]{{\def\numberline##1{##1\hskip 1em}\supp@l@subsection{#1}{#2}}}
\makeatother

\AtEndPreamble{
    \crefname{appendix}{Sec.}{Secs.}
    \Crefname{appendix}{Section}{Sections}
    \crefname{subappendix}{Sec.}{Secs.}
    \Crefname{subappendix}{Section}{Sections}
    \crefname{subsubappendix}{Sec.}{Secs.}
    \Crefname{subsubappendix}{Section}{Sections}
}

\title{MAGE: \modelfullname{} using Accidental Rulers}

\author{%
Guangzhao He$^{1,2}$ \quad Linyi Jin$^{1}$ \quad Pratul P. Srinivasan$^{1}$ \quad Hadar Averbuch-Elor$^{2}$ \\
Wei-Chiu Ma$^{2}$ \quad George Kopanas$^{1}$ \quad Noah Snavely$^{1}$ \quad Aleksander Ho{\l}y{\'n}ski$^{1}$ \\
Jonathan T. Barron$^{1}$ \quad Philipp Henzler$^{1}$ \quad Dor Verbin$^{1}$ \\[0.5em]
$^{1}$Google DeepMind \qquad $^{2}$Cornell University \\[0.3em]
\url{https://guangzhaohe.com/mage} \\[-10pt] %
}

\begin{document}

\maketitle
\addtocontents{toc}{\protect\setcounter{tocdepth}{-1}}

\begin{strip}
  \centering
  \includegraphics[width=\linewidth]{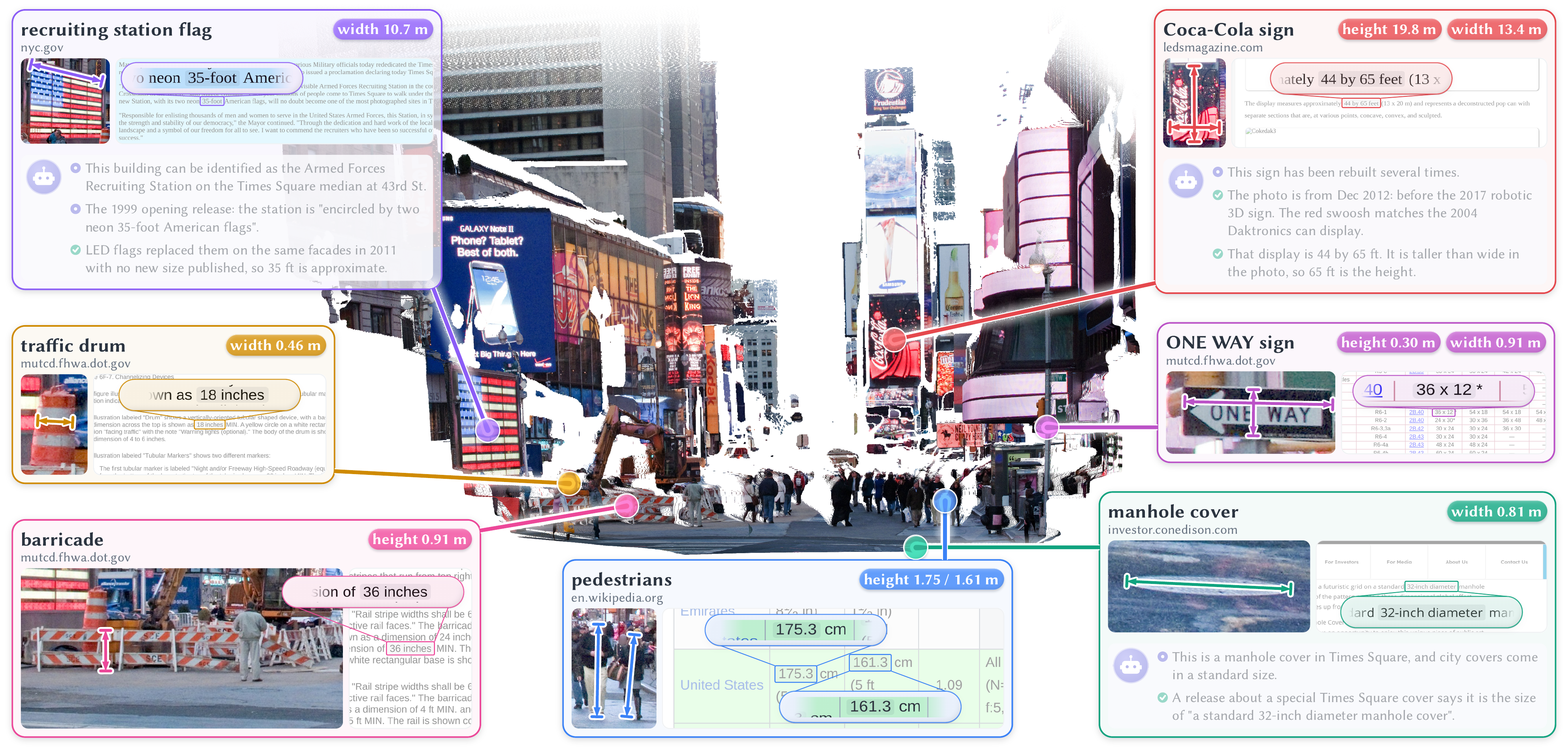}
  \vspace{-20pt}
  \captionsetup{hypcap=false}
  \captionof{figure}{\textbf{Accidental rulers.} 
  Real-world captured images often contain objects whose size follows a specific distribution which can be retrieved from the Internet.
  We use such objects and their distributions as \textit{accidental rulers} to ground scene geometry in metric scale.
  Here, we show a point cloud and identify a rich set of objects which can serve as accidental rulers.
  The boxes show object images and size information automatically retrieved from different websites using a pipeline based on vision-language models.
  }
  \label{fig:teaser}
  \captionsetup{hypcap=true}
\end{strip}

\begin{abstract}
Modern geometry estimation models can reliably recover relative scene geometry from an image or video, but often struggle to accurately estimate its metric scale.
Learning to estimate scale accurately requires large amounts of real-world data, which are difficult to collect outside of controlled indoor environments or driving vehicles.
As a result, current metric depth estimators rely heavily on synthetic datasets or narrow sensor domains, causing severe generalization errors when applied to arbitrary and unconstrained real-world inputs.
In this work, we unlock vast quantities of in-the-wild supervision by leveraging \textbf{accidental rulers}---objects present in images and videos, whose physical dimensions are known or can be found on the Internet.
To utilize these cues, we introduce an agentic pipeline that automatically identifies these rulers, retrieves their physical size distributions, and uses them as scale references to convert relative geometry into accurate metric depth.
Using this pipeline, we curate a diverse metric depth dataset of 100K frames derived from 2.3 million video clips, and use it to train a monocular metric depth model.
Our model outperforms existing state-of-the-art baselines, reducing average absolute relative error by 24.2\% on standard metric depth benchmarks across a varied collection of indoor and outdoor datasets, demonstrating that our agentic data curation pipeline offers a highly effective approach to obtaining scalable 3D vision training data grounded in real-world metric scale.
\end{abstract}

\section{Introduction}
\label{sec:intro}

Recovering 3D geometry at true metric scale from visual input remains a long-standing challenge in computer vision, with broad applications in robotics~\cite{fu2026capx,lu2026aspire}, spatial understanding~\cite{cho2026spatialclaw,dai2026sagent}, and visual generation~\cite{lin2026vista4d,yu2025trajectorycrafter}.
Multi-view reconstruction methods~\cite{schoenberger2016colmap,pan2024glomap,huang2025vipe,li2025megasam} can recover accurate relative 3D structure, but perspective camera projection leaves global scale inherently ambiguous without calibrated stereo baselines~\cite{scharstein2002taxonomy} or auxiliary sensors~\cite{campos2021orbslam3}.

Recent learning-based models~\cite{lin2026depthanything3,kong2026moge3,piccinelli2026unidepthv2,bochkovskii2025depthpro,yu2026infinidepth} have made substantial progress in estimating metric scene geometry, but their scale predictions remain brittle when tested outside their training domains and they often fail to generalize to diverse scenes.
This fundamental limitation stems from the nature of scale ambiguity: while geometric constraints such as parallelism, orthogonality, and vanishing lines~\cite{hartley2004multiple} provide strong cues for relative geometry, optical cues cannot reveal whether a scene spans millimeters or kilometers. Scale can only be disambiguated from images and videos by considering their semantics, which can be resolved, for example, by knowledge of the sizes of objects in the scene.

Supervising this semantic scale is severely bottlenecked by existing data. While synthetic datasets~\cite{deitke2023objaverse,zheng2023pointodyssey,roberts2021hypersim,wang2020tartanair} provide accurate geometric supervision, models trained on them struggle to generalize to real data due to severe domain gaps. Conversely, capturing real-world metric depth requires specialized, expensive sensor rigs (such as LiDAR scanners or RGB-D cameras)~\cite{baruch2021arkitscenes,yeshwanth2023scannetpp,vasiljevic2019diode}, restricting existing datasets to narrow domains like autonomous driving~\cite{geiger2012kitti,sun2020waymo} or indoor scenes~\cite{silberman2012nyuv2,dai2017scannet}.
Existing Internet videos, on the other hand, offer boundlessly scalable and diverse real-world imagery, but they typically lack metric-scale labels.

In this work, we unlock large-scale metric supervision from in-the-wild Internet videos by using incidental physical objects already present in captured scenes as measurements of metric scale.
Our key insight is that unconstrained video footage is densely populated with recognizable objects whose physical dimensions are standardized or well-documented. For example, a particular laptop model has known dimensions searchable on manufacturer catalogs, while an adult person's height follows a well-documented population distribution. Because these objects incidentally provide the missing metric reference for the entire scene, we name them \emph{accidental rulers}.

Leveraging accidental rulers at scale, however, requires solving a highly non-trivial problem: objects must be reliably detected and segmented, their image dimensions labeled, their metric sizes retrieved from the Internet, and a single consistent metric scale estimated across the entire scene. To this end, we design an agentic pipeline to discover appropriate objects in images and find their size distributions on the Internet to construct a posterior distribution over possible scene scales. We then solve for the maximum a posteriori estimate for the metric scale of each scene.

We combine this pipeline with multi-view relative geometry and camera foundation models, processing 2.3 million candidate unlabeled videos. We enforce geometric consistency and scale-uncertainty filtering to curate \textbf{RulerDepth-100K}, a dataset of 100K high-quality images with metric depth annotations. Finally, we train an amortized feed-forward monocular metric depth model, \textbf{\modelname{}}, on this dataset. Efficiently processing a single RGB image without relying on agents or web access, our model significantly outperforms all state-of-the-art metric depth estimators on average across seven real-world datasets.

Our main contributions are:
\begin{enumerate}
    \item \textbf{Accidental rulers and agentic pipeline:} We introduce a scalable agentic pipeline that identifies accidental rulers, retrieves their real-world size distributions, and infers a consistent scene scale via maximum a posteriori estimation.
    \item \textbf{RulerDepth-100K dataset:} We curate a large-scale, highly diverse dataset of 100K real-world images with accurate metric depth annotations, filtered from 2.3 million candidate unlabeled videos.
    \item \textbf{State-of-the-art amortized depth model:} We train an efficient monocular metric depth model that distills the agentic supervision into a feed-forward model, outperforming existing state-of-the-art baselines on average across diverse indoor and outdoor metric depth benchmarks.
\end{enumerate}
\section{Related work}
\label{sec:related}

\paragraph{Data-driven depth estimation.}
Early supervised methods learned to predict depth from monocular image cues and their spatial relationships~\cite{saxena2005learningdepth}.
Convolutional networks later learned to combine global depth prediction with local refinement~\cite{eigen2014depth}.
To generalize beyond individual training domains, MiDaS enables training across datasets with incompatible depth annotations through scale and shift invariant supervision~\cite{ranftl2022robust,ranftl2021dpt}, while Depth Anything and Depth Anything V2 further expand training through pseudo labeling~\cite{yang2024depthanything,yang2024depthanythingv2}.
To predict depth at metric scale, methods use metric prediction heads~\cite{bhat2023zoedepth}, explicitly account for camera variation~\cite{hu2024metric3dv2,piccinelli2024unidepth,piccinelli2026unidepthv2}, or extend relative point map prediction~\cite{wang2025moge,wang2024dust3r} with a separate scale estimate~\cite{wang2025moge2}.
Alongside scale recovery, recent methods improve geometric detail through high resolution processing, sparse 3D refinement, and implicit depth representations~\cite{bochkovskii2025depthpro,kong2026moge3,yu2026infinidepth}.
More recently, methods adapt pretrained generative models for more generalizable depth estimation~\cite{gabeur2026visionbanana,han2026sensenovavision,wang2026genception,ke2024marigold,gui2025depthfm,martingarcia2025finetuning}.
Beyond single images, Depth Anything 3 and VGGT jointly predict geometry and cameras from multiple views~\cite{lin2026depthanything3,wang2025vggt,wang2026vggtomega,keetha2026mapanything}.
ZipMap scales reconstruction through test time training~\cite{jin2026zipmap}, and
MetricAnything scales metric depth supervision across heterogeneous sources~\cite{yang2026metricanything}.
Despite strong relative geometry predictions, accurate metric scale estimation remains challenging, mostly due to limited real-world metric supervision.
We address this data bottleneck by introducing an agentic pipeline to extract metric supervision from in-the-wild videos, curating a metric depth dataset and training a model that substantially outperforms existing methods in metric depth estimation.

\paragraph{Size distributions and physical cues.}
Beyond learned metric depth estimation directly from available metric datasets, many works have explored using size distributions and physical cues for scene measurements.
Criminisi et al.~\cite{criminisi2000metrology} combine vanishing geometry with reference measurements to predict unknown object dimensions.
Other work uses object and human priors for camera estimation~\cite{zhu2020metrology,ponimatkin2022focal,muller2025reconstructing}, object recognition~\cite{hoiem2008perspective,ladicky2014pulling}, metric scale recovery~\cite{sucar2018bayesian,zhao2024metric,song2026metrichmsr,frost2018recovering,yang2019cubeslam,henning2022bodyslam}, as well as scene geometry, occlusion, and lighting~\cite{wang2020people,yu2023accidental,izadinia2017im2cad,nie2020total3dunderstanding,zhang2020perceiving}.
Object dimensions are also used to assign metric scale to 3D model datasets~\cite{savva2014scale,shao2017attribute} and reconstructed objects and scenes~\cite{zhang2020scaleaware,ponimatkin2025tracking,mousavian2017bounding}.
To further create metric datasets, Stereo4D~\cite{jin2025stereo4d} uses an assumed stereo baseline to reconstruct Internet stereo fisheye videos, while MetricScenes~\cite{xiangli2026honey} uses georeferenced images to assign metric scale to Internet photo reconstructions.
However, these pipelines require stereo videos or georeferenced images, restricting the data they can label.
In contrast, we use an agentic pipeline to discover accidental rulers in in-the-wild videos, enabling robust and accurate metric depth labeling at scale.

\paragraph{Agentic visual reasoning.}
Recent advances in vision-language models significantly improve their ability to reason about visual content.
Enhancing these models with external tools further expands their capabilities by grounding their reasoning with efficient and reliable visual tools~\cite{yao2023react,gupta2023visualprogramming,suris2023vipergpt}.
For spatial reasoning, agents use 3D tools to understand scenes and significantly improve performance across general tasks~\cite{yuan2024visualprogramming,wu2026spatialscore,cho2026spatialclaw,dai2026sagent}.
More recently, agents also demonstrate strong capabilities in reconstructing and refining 3D scenes through reasoning, coding, and iterative feedback~\cite{he2026thinking,yin2026viga}.
Our specialized agent combines visual reasoning, search grounding, and iterative feedback to robustly identify accidental rulers and gather physical size distributions for accurate scale estimation.

\begin{figure*}[t]
  \centering
  \includegraphics[width=\linewidth]{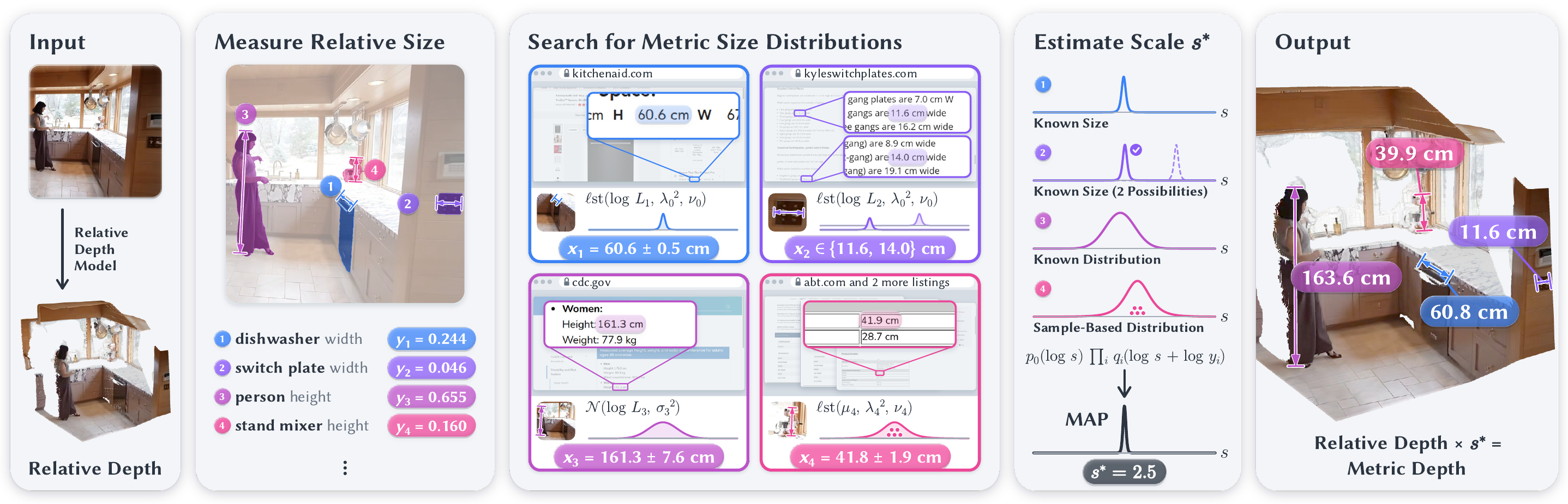}
  \vspace{-20pt}
  \caption{\textbf{Overview of the agentic metric scale estimation pipeline.}
  Given an input image or video, we first estimate relative depth and camera intrinsics.
  A VLM agent then identifies candidate accidental rulers (\cref{sec:method-observer}) and verifies their 2D endpoints, unprojecting them to measure relative 3D sizes $y_i$ (\cref{sec:method-labeler}).
  Another VLM agent retrieves the corresponding real-world size $x_i$ distributions from the Internet (\cref{sec:method-knowledge}).
  Finally, we combine the relative sizes and their metric size distributions to obtain a maximum a posteriori scale $s^*$  (\cref{sec:method-scale}), which we use for converting estimated relative geometry into metric scale. 
  }
  \label{fig:pipeline}
\end{figure*}

\section{Accidental rulers}
\label{sec:estimator}

Consider a scene with an accurate relative depth map obtained by an existing foundation model. Unlike classical monocular depth estimators that predict disparity up to an unknown affine ambiguity (scale and shift), modern feed-forward models~\cite{wang2025vggt,wang2026vggtomega} predict pixel-aligned 3D geometry that is accurate up to an unknown global scale factor with no depth shift.
Our goal in this work is therefore to estimate a global metric scale factor $s > 0$ which, when multiplied by the relative depth, yields accurate metric depth.
Because scale is strictly positive and multiplicative, we formulate the problem in log-space, and estimate $\theta = \log s$. 

Assume that the scene contains $N$ objects with unknown metric sizes $\mathcal{X} = \{x_1, \dots, x_N\}$, and observed relative sizes $\mathcal{Y}=\{y_1, \dots, y_N\}$ derived from the (relative) depth map.
Under the assumption that the relative depth is accurate up to the global scale factor $s$, the metric and relative sizes of every object are related by $x_i = s y_i$, or in log-space, $\log x_i = \theta + \log y_i$.

Although the exact metric sizes are unknown, our method uses a vision-language model to estimate a log-size distribution $q_i(\log x_i)$ for each object's metric size $x_i \in \mathcal{X}$.

Assuming that object sizes are conditionally independent given the log-scale $\theta$, the likelihood of observing relative size $y_i$ is $p(\log y_i \mid \theta) = q_i(\theta + \log y_i)$. Using Bayes' theorem, we can write the posterior distribution:
\begin{equation}
    \label{eq:scale-posterior}
    p(\theta \mid \mathcal{Y}) = \frac{1}{Z} p_0(\theta) \prod_{i=1}^{N} q_i(\theta + \log y_i),
\end{equation}
where $p_0(\theta)$ is a prior over $\theta$ and $Z$ is a normalization constant.

Our goal is to find the maximum a posteriori (MAP) estimate of $\theta$ defined as:
\begin{equation} \label{eq:mapestimator}
    \theta^* = \arg\max_\theta \left(\log p_0(\theta) + \sum_{i=1}^{N} \log q_i(\theta + \log y_i)\right),
\end{equation}
and we set the optimal scale to $s^* = \exp(\theta^*)$.

\subsection{Family of size distributions} \label{sec:distributions}

We use a vision-language model (VLM) to obtain the distribution of each object size $q_i(\log x_i)$, used for defining the posterior distribution and the estimator in~\cref{eq:mapestimator}. The family of distributions must represent three distinct scenarios.

\paragraph{Objects with known sizes.}
First, an observed object can have a known metric size, \eg, a computer monitor or a motor vehicle of known model. For this type of object we model its log-size $\log x_i$ using a narrow location-scale Student's t-distribution (in log-space):
\begin{equation}
    \log x_i \sim \ell\text{st}(\log L_i, \lambda_0^2, \nu_0),
\end{equation}
where the log-size of the object, $\log L_i$, is the mean of the distribution, and $\nu_0$ and $\lambda_0$ are the fixed degrees of freedom and scale parameter, respectively.

In cases where the object has a handful of potential sizes, \eg, a laptop model which comes in a few possible sizes, we use a mixture of location-scale Student's t-distributions with equal mixture coefficients.

\paragraph{Objects with known distributions.}
Second, an object may not have an exact known size, but instead follow a known distribution, \eg, a person's height, a hat, or a piece of fruit. 
The size of each of these types of objects follows a certain distribution, and we assume that our vision-language model can find it online. For this type of object we model its size as a log-normal distribution:
\begin{equation}
    \log x_i \sim \mathcal{N}(\log L_i, \sigma_i^2),
\end{equation}
where $\log L_i$ and $\sigma_i^2$ are the mean and variance of the log-size $\log x_i$, provided by the VLM.

\paragraph{Objects with sample-based distributions.}
Third, an object may have neither a known size nor a known distribution of sizes, but the VLM can find other objects on the Internet which belong to the same class. For example, the distribution of coffee table lengths may be impossible to obtain directly, but the VLM can find $M_i$ examples of coffee tables and their sizes, which we can use to construct a sample-based distribution. From the $M_i$ sample sizes, $L_i^{(1)}, \dots, L_i^{(M_i)}$, we construct a Student's t-distribution (in log-space), representing the posterior predictive distribution of the object's metric size~\cite{murphy2007conjugate}. We follow their formulation and set:
\begin{equation}
\begin{aligned}
    \log x_i &\sim \ell\text{st}(\mu_i, \lambda_i^2, \nu_i), \\
    \mu_i &= \frac{1}{M_i}\sum_{j=1}^{M_i} \log L_i^{(j)}, \quad \nu_i = M_i - 1,  \\
    \lambda_i^2 &= \frac{M_i+1}{M_i(M_i-1)}\sum_{j=1}^{M_i} \left(\log L_i^{(j)} - \mu_i\right)^2.
\end{aligned}
\end{equation}
As the sample size $M_i$ grows, the degrees of freedom $\nu_i$ increase and the heavy tails tighten towards a Gaussian, capturing the reduction in uncertainty in the distribution.

\section{Scale estimation pipeline}
\label{sec:method}

To accurately recover the metric scale $s^* = \exp(\theta^*)$ (defined in~\cref{eq:mapestimator}) from observed images or videos, we leverage \emph{accidental rulers}, which are objects that are naturally present in the scene. Our goal is to create a pipeline that automatically detects such objects, retrieves their size distributions $q_1(\log x_1), \dots, q_N(\log x_N)$, estimates their relative 3D dimensions $y_1, \dots, y_N$, and solves for $\theta^*$. Since we would like to have a general system that works for a large collection of object types, we rely on vision-language models (VLMs) with access to the Internet to construct the posterior distribution, and then we find the optimal log-scale $\theta^*$.

In this section, we describe every stage of our pipeline. First, we use the VLM to identify candidate objects which could have informative sizes (\cref{sec:method-observer}). Then for each candidate object, we use the VLM to label its size $y_i$ using the relative depth map (\cref{sec:method-labeler}). We then use the VLM to retrieve a metric size distribution $q_i(\log x_i)$ from the Internet (\cref{sec:method-knowledge}). Finally, we use the MAP estimator from~\cref{sec:estimator} to obtain the optimal scale $s^*$ which can be used to convert the relative depth to metric depth (\cref{sec:method-scale}). An overview of the system is shown in~\cref{fig:pipeline}.

\subsection{Identifying candidate accidental rulers}
\label{sec:method-observer}

At this stage our goal is to identify candidate accidental rulers. First, a VLM inspects the image (or for a video every one of its frames) to propose object categories that could plausibly provide information about metric scale, \ie, objects that could belong to one of the families of size distributions in~\cref{sec:distributions}. We require that each of these objects has at least one fully visible dimension (\eg, one visible side of a box-shaped object whose size is known). Each suggested object category is supplied as a text prompt to SAM 3~\cite{carion2026sam3}, which returns a bounding box for the object, as well as a segmentation mask and confidence score to be used in later parts of the pipeline.

Next, every instance is independently verified by another VLM: it first receives the object category and the full image with a tight bounding box overlaid around the instance. The VLM then assigns the object a name and a detailed text description, and confirms that there exists at least one fully visible, unoccluded dimension.

For a video or multi-frame sequence, we would like to associate observations of the same object across all frames to obtain a more stable estimate of its relative size and avoid the inefficiency caused by labeling the same object multiple times.
To do this, we use a dense feature matcher~\cite{edstedt2026romav2} to estimate dense correspondence for every pair of input frames. For each such pair of frames, we warp the object's mask from one frame to the other, and compute the pairwise intersection over union (IoU). We then find a one-to-one instance assignment using Hungarian matching~\cite{kuhn1955hungarian}, discarding matches with IoU smaller than $0.3$. Finally, we group the pairwise matches obtained by this process into full multi-frame object tracks, one for each object.

\subsection{Measuring relative sizes}
\label{sec:method-labeler}

After identifying the candidate objects, we measure their relative sizes $y_1, \dots, y_N$ from relative scene geometry. Given an input image or video, we estimate relative depth and camera intrinsics using a custom geometry estimation pipeline (see full description in the supplementary material), and we label the endpoints of each object, use their depth to unproject them to their respective 3D points $Y_\text{start}$ and $Y_\text{end}$ and obtain the relative size of the object $y_i = \|Y_\text{start} - Y_\text{end}\|_2$. 

\begin{figure}[t]
  \centering
  \includegraphics[width=\linewidth]{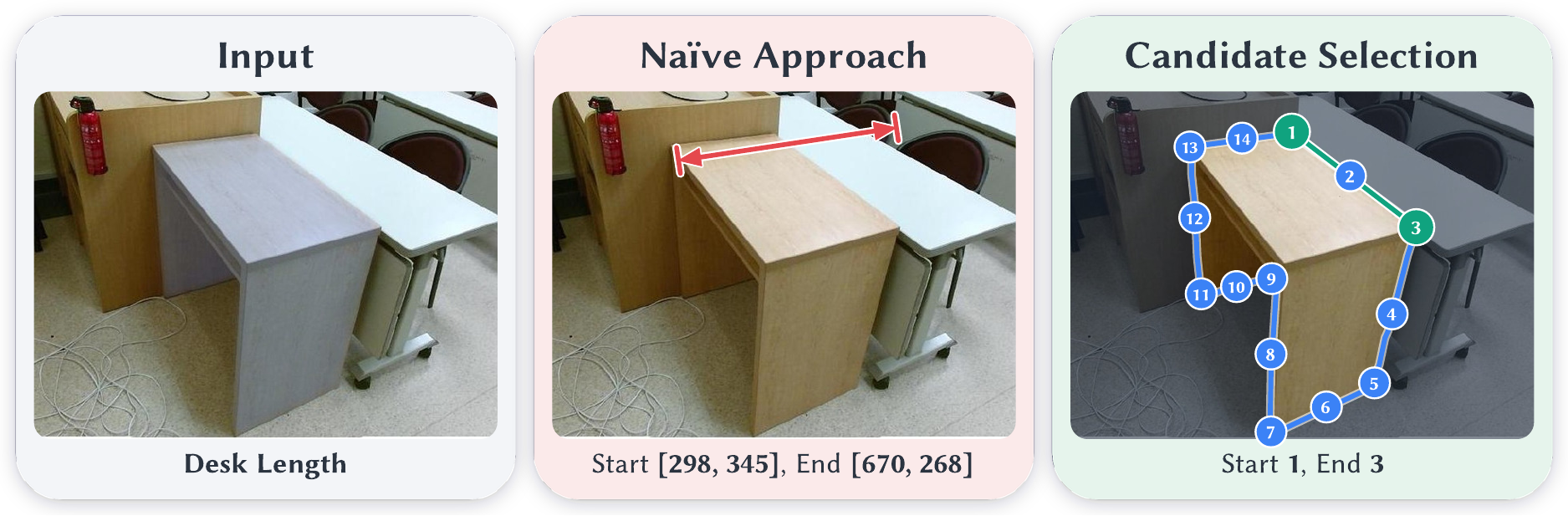}
  \vspace{-15pt}
  \caption{\textbf{Labeling dimension endpoints.}
  Directly asking a VLM to predict the 2D coordinates corresponding to the endpoints of an object often fails (middle).
  We instead sample numbered candidate points from the SAM 3 contour (see~\cref{sec:method-labeler}) and ask the VLM to select two endpoints (right).
  In this example, the selected points are 1 and 3, which match the desk's length.}
  \label{fig:endpoint-selection}
\end{figure}

Labeling an object's 2D endpoints is a surprisingly complex task. This is because the endpoints depend on the semantics of the object, its shape, and the 3D geometry of the scene. We therefore use a VLM for this task as well. However, due to image tokenization, current VLMs struggle with fine-grained spatial precision, so simply asking a VLM to label the endpoint pixels often fails (see~\cref{fig:endpoint-selection}).

We therefore simplify the task by providing candidate points and asking the VLM to select two of them. Specifically, we use the binary mask obtained by SAM 3 (see~\cref{sec:method-observer}), extract its boundary contour to sample a discrete set of candidate keypoints using Harris corners~\cite{harris1988combined} (uniformly filling gaps between corners), and render their indices on the prompt image. The VLM is then used to select the indices of the endpoints. See~\cref{fig:endpoint-selection} for an example of this process and the supplementary material for more details.

To further reduce labeling errors, we introduce two verification steps. First, we prompt the VLM to inspect the endpoints reprojected across multiple camera viewpoints, and verify that they are on the boundaries of the object. Second, when multiple dimensions are labeled on the same object, we verify that the annotated axes are mutually orthogonal in 3D. See the supplementary material for details. Dimensions that pass all checks are used as accidental rulers.

\subsection{Retrieving size distributions}
\label{sec:method-knowledge}

After measuring the relative size $y_i$ of each object dimension, our goal is to retrieve the distribution of the object's metric size $q_i(\log x_i)$ from the Internet, using a VLM.

For efficiency, we operate on a single frame, so in the case of video data, we first select the frame in which the object is clearest and largest (measured using an image Laplacian and the number of pixels in the segmentation mask).

Given the single extracted image, the VLM is asked to use both its prior knowledge and Internet search access to classify each object into one of the three distribution types from~\cref{sec:distributions}.
If the VLM determines that an object has known metric size or distribution, it retrieves the appropriate distribution parameters.
For sample-based distributions, we use a reverse image search tool to retrieve up to 20 candidate URLs containing similar objects.
We use a VLM to examine each candidate independently, determine whether it depicts a comparable object, and if so, retrieve its physical dimensions for estimating the distribution parameters.

\subsection{Metric scale estimation}
\label{sec:method-scale}

After obtaining the relative sizes $y_1, \dots, y_N$, and the distributions $q_1(\log x_1), \dots, q_N(\log x_N)$, we estimate the scene scale $s^*$ following the formulation in~\cref{sec:estimator}.

We obtain the MAP estimator in~\cref{eq:mapestimator} by maximizing the posterior distribution using RANSAC~\cite{fischler1981random}, in order to reject inconsistent measurements. We find that using an uninformative uniform prior for $p_0(\theta)$ works best so we set it to a constant in all of our experiments.
Since the combined objective involves Student's $t$ distributions, it has no closed-form solution, so we find the solution using grid search.
For objects with multiple size variants, we consider each one as a separate proposal and rely on RANSAC to select the correct size and reject the others.

After the optimal scale $s^*$ is obtained, it is multiplied by the relative depth to obtain metric depth.

\begin{table*}[t]
\centering
\caption{\textbf{Amortized monocular metric depth estimation across seven datasets.}
All models predict depth from a single image without ground-truth intrinsics.
We report AbsRel ($\downarrow$) and $\delta_1$ ($\uparrow$) in percent, with the ``Average'' column showing unweighted means across all datasets.
We mark the \textbf{best} and \underline{second best} in each column. Darker green shading indicates better scores.}
\label{tab:amortized-results}
\vspace{-5pt}
\begingroup
\definecolor{scorebest}{rgb}{0.65,0.85,0.70}
\setlength{\tabcolsep}{3pt}
\renewcommand{\arraystretch}{1.2}
\scriptsize
\newlength{\amortizedmetricwidth}
\settowidth{\amortizedmetricwidth}{AbsRel $\downarrow$}
\resizebox{\textwidth}{!}{%
\begin{tabular}{l*{16}{>{\centering\arraybackslash}m{\amortizedmetricwidth}}}
\toprule
\multirow{2}{*}[-\dimexpr(\aboverulesep+\belowrulesep+\cmidrulewidth)/2\relax]{Method} & \multicolumn{2}{c}{Average} & \multicolumn{2}{c}{Bonn~\cite{palazzolo2019refusion}} & \multicolumn{2}{c}{NYUv2~\cite{silberman2012nyuv2}} & \multicolumn{2}{c}{KITTI~\cite{geiger2012kitti}} & \multicolumn{2}{c}{ETH3D~\cite{schops2017eth3d}} & \multicolumn{2}{c}{DIODE~\cite{vasiljevic2019diode}} & \multicolumn{2}{c}{iBims-1~\cite{koch2019evaluation}} & \multicolumn{2}{c}{HAMMER~\cite{jung2023geometry}} \\
\cmidrule(lr){2-3} \cmidrule(lr){4-5} \cmidrule(lr){6-7} \cmidrule(lr){8-9} \cmidrule(lr){10-11} \cmidrule(lr){12-13} \cmidrule(lr){14-15} \cmidrule(lr){16-17}
 & AbsRel $\downarrow$ & $\delta_1\uparrow$ & AbsRel $\downarrow$ & $\delta_1\uparrow$ & AbsRel $\downarrow$ & $\delta_1\uparrow$ & AbsRel $\downarrow$ & $\delta_1\uparrow$ & AbsRel $\downarrow$ & $\delta_1\uparrow$ & AbsRel $\downarrow$ & $\delta_1\uparrow$ & AbsRel $\downarrow$ & $\delta_1\uparrow$ & AbsRel $\downarrow$ & $\delta_1\uparrow$ \\
\midrule
ZoeDepth~\cite{bhat2023zoedepth} & \cellcolor{scorebest!0.00!white}35.54 & \cellcolor{scorebest!0.00!white}57.61 & \cellcolor{scorebest!0.00!white}12.72 & \cellcolor{scorebest!0.00!white}92.48 & \cellcolor{scorebest!0.00!white}10.97 & \cellcolor{scorebest!0.00!white}91.92 & \cellcolor{scorebest!2.90!white}16.99 & \cellcolor{scorebest!75.49!white}85.39 & \cellcolor{scorebest!0.00!white}57.14 & \cellcolor{scorebest!8.66!white}33.72 & \cellcolor{scorebest!0.05!white}39.31 & \cellcolor{scorebest!0.00!white}29.31 & \cellcolor{scorebest!3.30!white}17.42 & \cellcolor{scorebest!3.23!white}67.22 & \cellcolor{scorebest!0.00!white}94.27 & \cellcolor{scorebest!0.00!white}3.23 \\
Depth Pro~\cite{bochkovskii2025depthpro} & \cellcolor{scorebest!3.75!white}23.92 & \cellcolor{scorebest!0.77!white}62.70 & \cellcolor{scorebest!28.98!white}7.88 & \cellcolor{scorebest!1.21!white}93.70 & \cellcolor{scorebest!0.02!white}10.69 & \cellcolor{scorebest!0.00!white}91.87 & \cellcolor{scorebest!0.23!white}23.50 & \cellcolor{scorebest!6.67!white}38.33 & \cellcolor{scorebest!0.95!white}38.47 & \cellcolor{scorebest!7.84!white}32.83 & \cellcolor{scorebest!2.01!white}31.93 & \cellcolor{scorebest!1.71!white}37.67 & \cellcolor{scorebest!7.24!white}15.87 & \cellcolor{scorebest!36.45!white}81.46 & \cellcolor{scorebest!13.43!white}39.08 & \cellcolor{scorebest!84.43!white}63.01 \\
UniDepthV1~\cite{piccinelli2024unidepth} & \cellcolor{scorebest!6.48!white}22.09 & \cellcolor{scorebest!7.86!white}69.21 & \cellcolor{scorebest!85.06!white}6.41 & \cellcolor{scorebest!75.47!white}97.42 & \cellcolor{scorebest!49.32!white}7.60 & \cellcolor{scorebest!100.00!white}\textbf{97.56} & \cellcolor{scorebest!100.00!white}\textbf{4.68} & \cellcolor{scorebest!100.00!white}\textbf{98.41} & \cellcolor{scorebest!0.00!white}56.90 & \cellcolor{scorebest!0.00!white}14.88 & \cellcolor{scorebest!59.66!white}17.13 & \cellcolor{scorebest!78.14!white}71.85 & \cellcolor{scorebest!0.00!white}23.77 & \cellcolor{scorebest!0.00!white}57.60 & \cellcolor{scorebest!14.54!white}38.18 & \cellcolor{scorebest!61.45!white}46.75 \\
UniDepthV2~\cite{piccinelli2026unidepthv2} & \cellcolor{scorebest!13.10!white}19.49 & \cellcolor{scorebest!34.06!white}77.69 & \cellcolor{scorebest!98.71!white}\underline{6.19} & \cellcolor{scorebest!87.17!white}\underline{97.67} & \cellcolor{scorebest!0.36!white}10.21 & \cellcolor{scorebest!2.46!white}93.49 & \cellcolor{scorebest!26.18!white}\underline{9.15} & \cellcolor{scorebest!86.85!white}91.50 & \cellcolor{scorebest!16.05!white}20.72 & \cellcolor{scorebest!57.96!white}69.53 & \cellcolor{scorebest!0.00!white}42.97 & \cellcolor{scorebest!19.85!white}51.72 & \cellcolor{scorebest!100.00!white}\textbf{9.01} & \cellcolor{scorebest!97.24!white}\underline{93.15} & \cellcolor{scorebest!14.56!white}38.16 & \cellcolor{scorebest!61.52!white}46.80 \\
Depth Anything 3~\cite{lin2026depthanything3} & \cellcolor{scorebest!34.10!white}15.55 & \cellcolor{scorebest!19.77!white}73.93 & \cellcolor{scorebest!48.55!white}7.20 & \cellcolor{scorebest!68.12!white}97.25 & \cellcolor{scorebest!41.57!white}7.75 & \cellcolor{scorebest!8.81!white}94.36 & \cellcolor{scorebest!0.00!white}30.10 & \cellcolor{scorebest!0.00!white}20.14 & \cellcolor{scorebest!37.09!white}14.94 & \cellcolor{scorebest!74.66!white}79.64 & \cellcolor{scorebest!41.80!white}18.98 & \cellcolor{scorebest!52.40!white}64.25 & \cellcolor{scorebest!54.63!white}10.75 & \cellcolor{scorebest!61.45!white}87.01 & \cellcolor{scorebest!80.05!white}\underline{19.10} & \cellcolor{scorebest!100.00!white}\textbf{74.87} \\
UniK3D~\cite{piccinelli2025unik3d} & \cellcolor{scorebest!40.74!white}14.78 & \cellcolor{scorebest!74.01!white}\underline{84.86} & \cellcolor{scorebest!0.50!white}11.24 & \cellcolor{scorebest!50.27!white}96.78 & \cellcolor{scorebest!1.14!white}9.88 & \cellcolor{scorebest!0.50!white}92.82 & \cellcolor{scorebest!23.48!white}9.55 & \cellcolor{scorebest!94.95!white}\underline{95.77} & \cellcolor{scorebest!37.45!white}14.88 & \cellcolor{scorebest!81.53!white}83.72 & \cellcolor{scorebest!49.93!white}18.06 & \cellcolor{scorebest!82.47!white}\underline{73.03} & \cellcolor{scorebest!89.20!white}\underline{9.34} & \cellcolor{scorebest!100.00!white}\textbf{93.57} & \cellcolor{scorebest!28.19!white}30.53 & \cellcolor{scorebest!77.99!white}58.31 \\
MoGe-3~\cite{kong2026moge3} & \cellcolor{scorebest!41.51!white}14.70 & \cellcolor{scorebest!31.86!white}77.18 & \cellcolor{scorebest!7.43!white}9.38 & \cellcolor{scorebest!1.93!white}93.91 & \cellcolor{scorebest!98.76!white}\underline{6.90} & \cellcolor{scorebest!61.62!white}96.69 & \cellcolor{scorebest!1.18!white}19.71 & \cellcolor{scorebest!25.78!white}55.28 & \cellcolor{scorebest!80.75!white}10.05 & \cellcolor{scorebest!89.07!white}88.16 & \cellcolor{scorebest!61.48!white}16.97 & \cellcolor{scorebest!65.96!white}68.40 & \cellcolor{scorebest!10.25!white}15.10 & \cellcolor{scorebest!21.36!white}76.98 & \cellcolor{scorebest!46.88!white}24.79 & \cellcolor{scorebest!81.43!white}60.81 \\
MoGe-2~\cite{wang2025moge2} & \cellcolor{scorebest!44.96!white}\underline{14.36} & \cellcolor{scorebest!44.22!white}79.83 & \cellcolor{scorebest!13.34!white}8.79 & \cellcolor{scorebest!5.73!white}94.54 & \cellcolor{scorebest!100.00!white}\textbf{6.89} & \cellcolor{scorebest!63.50!white}\underline{96.74} & \cellcolor{scorebest!2.43!white}17.56 & \cellcolor{scorebest!40.05!white}64.85 & \cellcolor{scorebest!81.61!white}\underline{9.98} & \cellcolor{scorebest!90.25!white}\underline{88.85} & \cellcolor{scorebest!64.49!white}\underline{16.72} & \cellcolor{scorebest!64.23!white}67.89 & \cellcolor{scorebest!13.12!white}14.52 & \cellcolor{scorebest!33.17!white}80.59 & \cellcolor{scorebest!41.97!white}26.02 & \cellcolor{scorebest!87.56!white}65.34 \\
\midrule
\modelname{} (Ours) & \cellcolor{scorebest!100.00!white}\textbf{10.88} & \cellcolor{scorebest!100.00!white}\textbf{88.40} & \cellcolor{scorebest!100.00!white}\textbf{6.17} & \cellcolor{scorebest!100.00!white}\textbf{97.92} & \cellcolor{scorebest!20.02!white}8.36 & \cellcolor{scorebest!26.38!white}95.48 & \cellcolor{scorebest!25.70!white}9.22 & \cellcolor{scorebest!87.10!white}91.63 & \cellcolor{scorebest!100.00!white}\textbf{8.84} & \cellcolor{scorebest!100.00!white}\textbf{94.55} & \cellcolor{scorebest!100.00!white}\textbf{14.41} & \cellcolor{scorebest!100.00!white}\textbf{77.59} & \cellcolor{scorebest!31.28!white}12.30 & \cellcolor{scorebest!66.17!white}87.91 & \cellcolor{scorebest!100.00!white}\textbf{16.89} & \cellcolor{scorebest!98.53!white}\underline{73.72} \\
\bottomrule
\end{tabular}}
\endgroup
\end{table*}

\section{Amortized metric depth estimation}
\label{sec:amortized-model}

\begin{figure}[t]
  \centering
  \includegraphics[width=\linewidth]{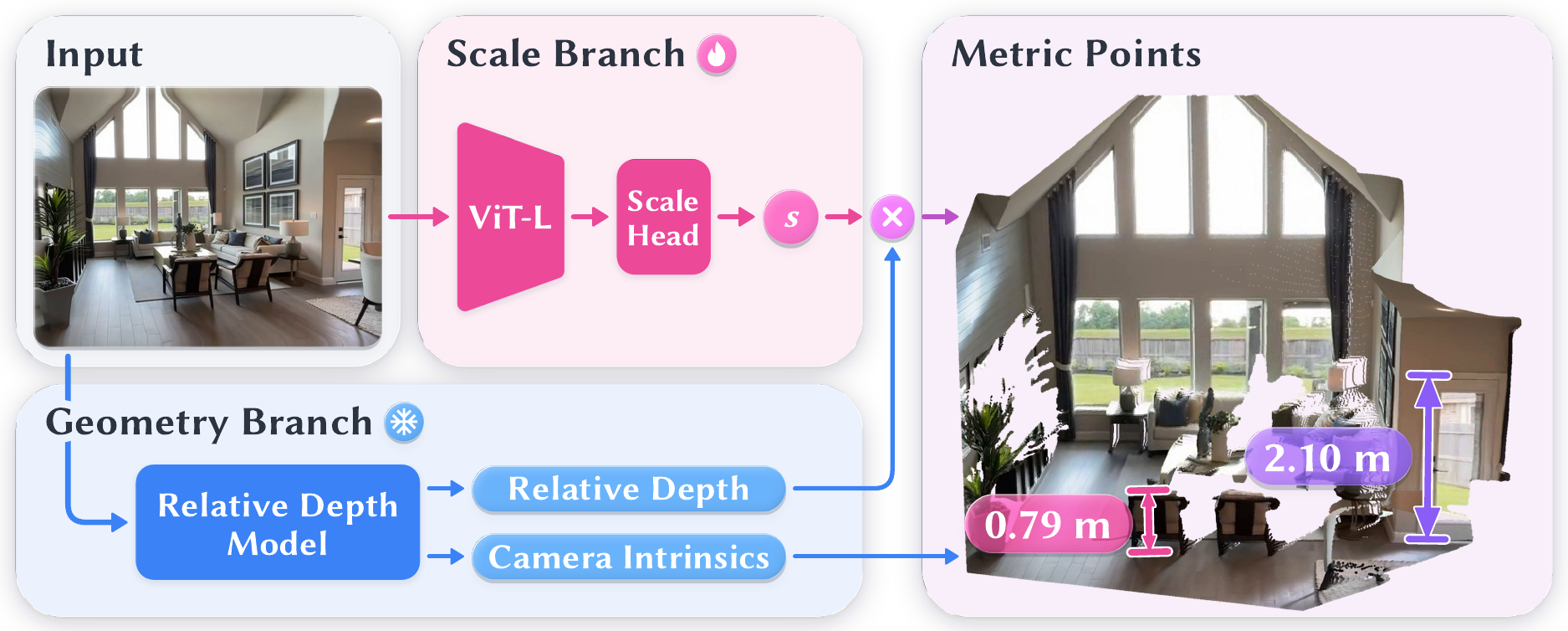}
  \vspace{-15pt}
  \caption{\textbf{Overview of \modelname{}.}
  Given an input image, a pretrained depth model~\cite{kong2026moge3} provides relative 3D points, while a separate scale branch predicts a metric scale $s$.
  We train only the scale backbone using \textbf{RulerDepth-100K}, keeping the relative depth model frozen.
  During training, we supervise the predicted scale using scale labels from our agentic pipeline.
  This allows the model to learn metric scale from our labels while entirely preserving the base model's relative geometry.
  During inference, we multiply the relative points by the predicted scale to obtain metric points.
  }
  \label{fig:amortized-model}
\end{figure}

We use our agentic metric depth estimation pipeline to create a real-world metric depth dataset from Internet images and videos, and use it to train a metric depth estimator.

\subsection{Dataset}
\label{sec:rulerdepth}

Our goal is to create a high-quality real-world dataset with accurate metric depth. We process 2.3 million videos and multi-view images from a diverse collection of indoor and outdoor footage originating from five datasets: EPIC-KITCHENS~\cite{damen2022epickitchens}, HD-EPIC~\cite{perrett2025hdepic}, Ego-Exo4D~\cite{grauman2024egoexo4d}, DL3DV-10K~\cite{ling2024dl3dv}, and SpatialVID~\cite{wang2026spatialvid}. We use a custom geometry estimation pipeline combining VGGT-$\Omega$~\cite{wang2026vggtomega} and MoGe-3~\cite{kong2026moge3} (see supplementary material for full details). Throughout the agentic pipeline, we use Gemini 3.5 Flash~\cite{googledeepmind2026gemini35flash} to balance visual reasoning capabilities with inference cost, and leverage Google Search and Google Images as search tools.

For each video, we first use CropFormer's segmentation~\cite{qilu2023high} to select a target frame which contains the most distinct objects. This process prevents using overly blurry, uniform, or uninformative frames. We then extract a temporal window around the chosen frame to recover clean relative depth, pruning scenes with severe geometric disagreement. Finally, we apply our pipeline to the target frame for all input videos to obtain metric depth. We also compute the variance of $\log s=\theta$ under the posterior distribution $p(\theta \mid \mathcal{Y})$, which we use as a measure of data quality: our dataset, \textbf{RulerDepth-100K}, comprises the 100K images whose variance values are the lowest.

\subsection{Amortized depth estimation}
\label{sec:memoge}

We use our new RulerDepth-100K data to train an amortized metric depth estimator, \textbf{\modelname{}} (\modelfullname{}), illustrated in~\cref{fig:amortized-model}.
We build on MoGe-3~\cite{kong2026moge3}, which predicts relative geometry and scale from a shared DINOv2 ViT-L backbone; we copy its pretrained backbone to form a separate scale branch.
During inference, just like MoGe-3, we multiply the relative points by the predicted scale to produce metric points.

During training, we freeze the original geometry branch and train only the scale branch with AdamW~\cite{loshchilov2019decoupled}. To account for potential errors in the pipeline's estimated scale, we use a weighted L2 loss:
\begin{equation} \label{eq:mogeloss}
    \mathcal{L} = \frac{1}{M}\sum_{i=1}^M \operatorname{sg}(w_i)\left(\log s_i - \log s_i^*\right)^2,
\end{equation}
where $\operatorname{sg}(\cdot)$ denotes the stop-gradient operator, and:
\begin{equation}
    w_i=w_\text{min} + (1 - w_\text{min}) \exp\!\left( -\frac{(\log s_i - \log s_i^*)^2}{2\tau^2} \right).
\end{equation}

We set $w_\text{min} = 0.32$ and $\tau = 0.22$. This dampens the gradient contribution of examples with large scale discrepancies, preventing outliers from destabilizing training.

\section{Experiments}
\label{sec:experiments}

\begin{figure}[t]
  \centering
  \includegraphics[width=\linewidth]{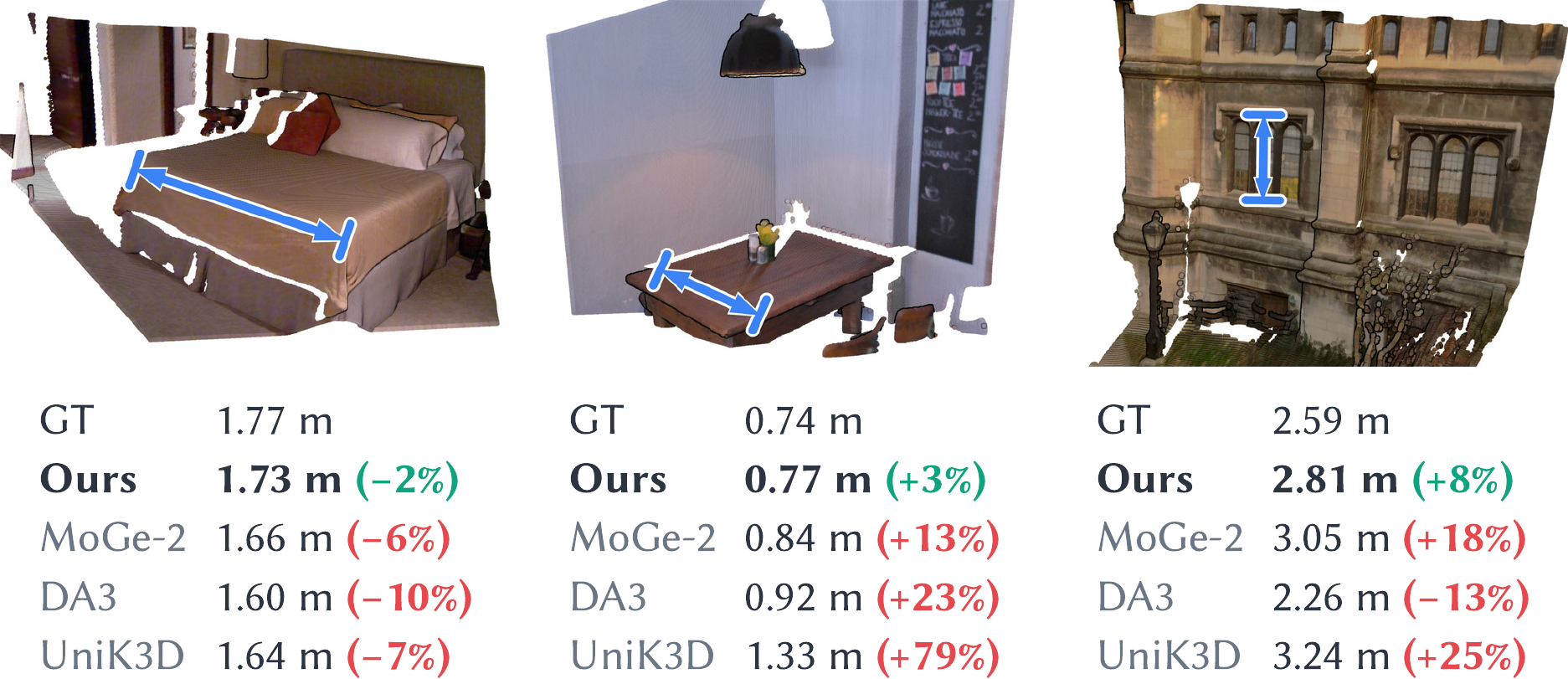}
  \vspace{-15pt}
  \caption{\textbf{Qualitative comparison of metric geometry.}
  We compare metric reconstructions from \modelname{} and three baselines on indoor and outdoor evaluation images.
  We mark a measured object on each point cloud and report its estimated and ground truth length in meters.
  Signed relative errors are shown as percentages in parentheses.
  Across these examples, \modelname{} predicts metric distances closest to the ground truth, while baseline methods under- or overestimate the underlying scene scale.}
  \label{fig:amortized-qualitative}
\end{figure}

We evaluate our work in two ways. First, in~\cref{sec:experiments-amortized} we evaluate the performance of our amortized monocular depth model against state-of-the-art baselines on public benchmarks, showing that training \modelname{} on RulerDepth-100K significantly improves metric depth accuracy compared with state-of-the-art models. In the supplementary material, we also show how the model's performance scales with the amount of training data.

Second, in~\cref{sec:experiments-agent} we evaluate the accuracy of the agentic pipeline that created the training data, showing that it achieves state-of-the-art metric depth estimation on both monocular images and videos. We also perform ablation studies to motivate the design of our agentic pipeline.

Throughout the paper, we report standard depth prediction metrics: absolute relative error (AbsRel) and threshold accuracy ($\delta_1$) with a threshold of 1.25. Metrics are only computed on pixels with valid ground truth and averaged over images within each dataset.

\subsection{\modelname{}}
\label{sec:experiments-amortized}

\paragraph{Evaluation settings.}
\label{sec:monocular-eval-setting}
We evaluate real-world monocular metric depth performance on seven captured datasets: Bonn~\cite{palazzolo2019refusion}, NYUv2~\cite{silberman2012nyuv2}, KITTI~\cite{geiger2012kitti}, ETH3D~\cite{schops2017eth3d}, DIODE~\cite{vasiljevic2019diode}, iBims-1~\cite{koch2019evaluation}, and HAMMER~\cite{jung2023geometry}, covering diverse indoor and outdoor scenes.
We compare \modelname{} with ZoeDepth~\cite{bhat2023zoedepth}, Depth Pro~\cite{bochkovskii2025depthpro}, UniDepthV1~\cite{piccinelli2024unidepth}, UniDepthV2~\cite{piccinelli2026unidepthv2}, Depth Anything 3~\cite{lin2026depthanything3}, UniK3D~\cite{piccinelli2025unik3d}, MoGe-2~\cite{wang2025moge2}, and MoGe-3~\cite{kong2026moge3} on the same evaluation images.
Each model predicts metric depth from a single RGB image without ground truth camera intrinsics.

\paragraph{Quantitative evaluation.}
We report the quantitative results across all datasets and models in~\cref{tab:amortized-results}.
The table shows that \modelname{} significantly improves metric prediction accuracy (24.2\% lower average absolute relative error compared with the best existing model, and 26.0\% better than MoGe-3), achieving state-of-the-art performance.

\paragraph{Qualitative evaluation.}
\cref{fig:amortized-qualitative} shows a comparison of metric 3D points from \modelname{} and prior work on images from the evaluation datasets.
We label 3D distances between the same pairs of image points to compare the predicted object scale with ground truth measurements.
\modelname{} predicts distances closer to the ground truth across diverse indoor and outdoor examples, where baseline methods fail to produce accurate scene scales.

\begin{figure}[t]
  \centering
  \includegraphics[width=\linewidth]{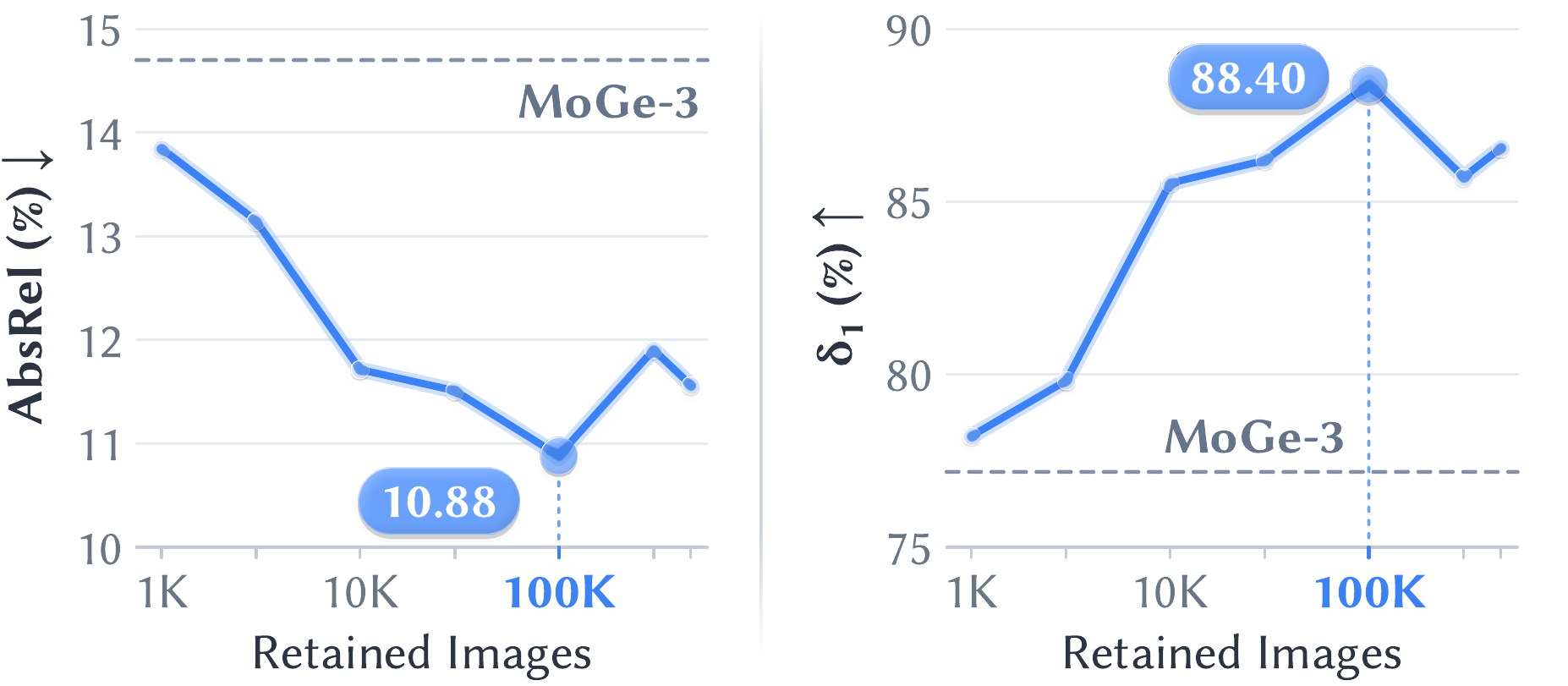}
  \vspace{-15pt}
  \caption{\textbf{Tradeoff between dataset size and quality.}
  We pick the $M$ retained images with lowest posterior variance of scale and use them to train \modelname{}.
  The quality of the data decreases as its size grows, but the model's generalization capabilities improve. We find that the optimal size in our experiments is around 100K examples.
  }
  \label{fig:acceptance-threshold}
\end{figure}

\paragraph{Tradeoff between dataset size and quality.}
RulerDepth-100K contains the 100K images with the lowest posterior scale variance selected from the 461K examples successfully labeled by our pipeline across 2.3 million processed candidates. The choice of dataset size presents a clear tradeoff: more images improve the generalization of the method, but the larger the dataset, the lower its average quality.

We validate the choice of training \modelname{} on 100K examples by training our model (with the same initialization and training) on the $M$ lowest variance images, where $M$ is between 1K and 461K. \cref{fig:acceptance-threshold} shows that using 100K images achieves the best average metrics among the dataset sizes.

\subsection{Agent pipeline}
\label{sec:experiments-agent}

\paragraph{Evaluation settings.}
We evaluate the quality of the agentic pipeline using the same evaluation datasets as the amortized model in~\cref{sec:monocular-eval-setting}. 

We additionally sample 111 real-world captured image sequences from Bonn~\cite{palazzolo2019refusion}, HAMMER~\cite{jung2023geometry}, KITTI~\cite{geiger2012kitti}, ScanNetv2~\cite{dai2017scannet}, and TUM~\cite{sturm2012benchmark}. We use ten frames per sequence (1,110 frames in total) as input to the agent and all baselines.
We compare our pipeline with VeloDepth~\cite{piccinelli2026velodepth}, Video Depth Anything~\cite{chen2025videodepthanything}, Depth Anything 3 (DA3)~\cite{lin2026depthanything3}, CUT3R~\cite{wang2025cut3r}, TTT3R~\cite{chen2026ttt3r}, MapAnything~\cite{keetha2026mapanything}, Mem3R~\cite{liu2026mem3r}, and ViPE~\cite{huang2025vipe} on the same evaluation data.

\begin{figure}[t]
  \centering
  \includegraphics[width=\linewidth]{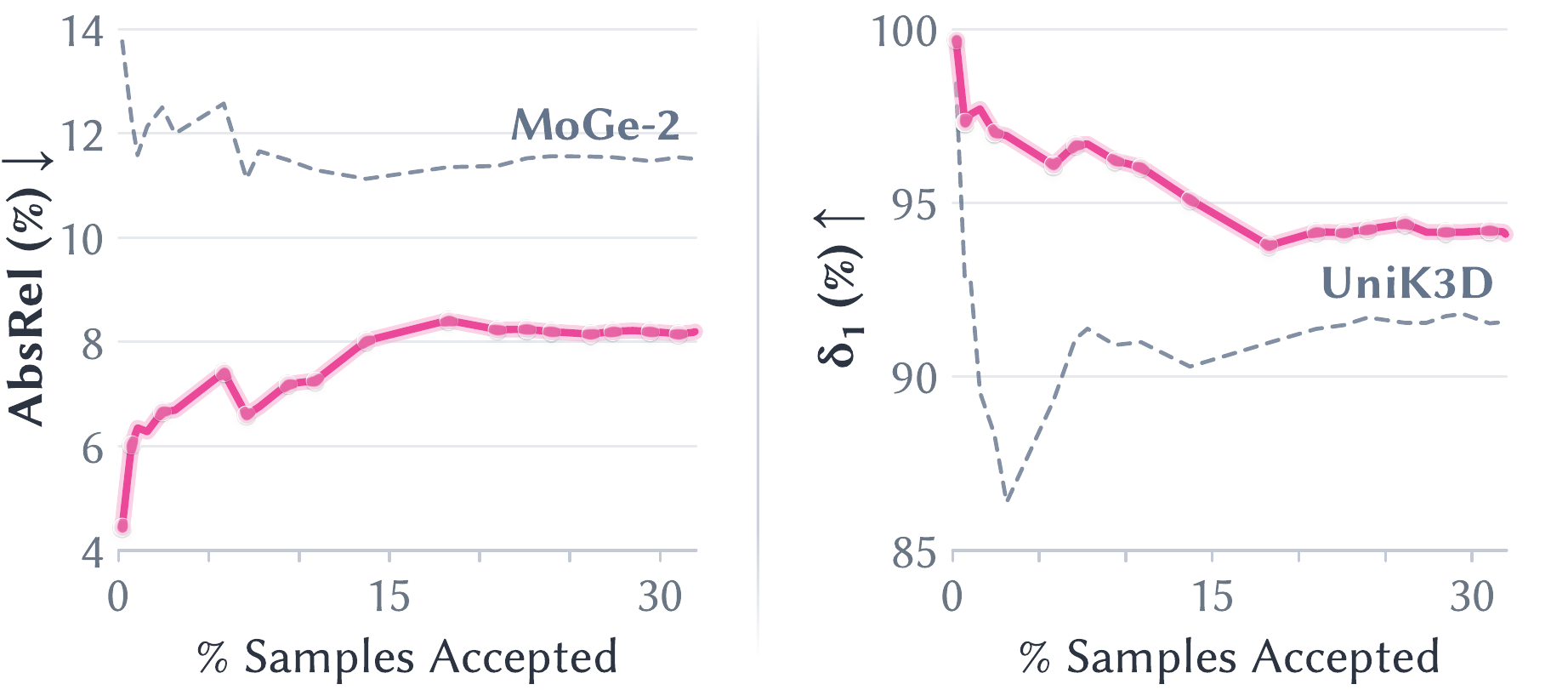}
  \vspace{-20pt}
  \caption{\textbf{Higher variance samples reduce mean accuracy.}
  Varying the posterior scale variance threshold controls the tradeoff between the fraction of cases being accepted and metric accuracy (here averaged across the seven benchmarks). 
  As the variance threshold is relaxed to include samples with higher variance, the mean accuracy decreases.
  Dashed curves show the best baselines (MoGe-2, UniK3D) evaluated on identical accepted subsets.
  }
  \label{fig:agent-accuracy-coverage}
\end{figure}

\paragraph{Accuracy vs.\ variance threshold.}
In addition to the optimal scale $s^*$, our pipeline produces the posterior scale variance, which provides a principled measure of scale uncertainty.
By sweeping a threshold on this variance, we selectively retain scenes with low uncertainty. In~\cref{fig:agent-accuracy-coverage}, we plot the fraction of accepted images against metric depth accuracy across the seven monocular datasets.

At strict thresholds (low posterior variance), the agent achieves an extremely low $\sim$4\% absolute relative error and near-100\% $\delta_1$ accuracy. As the threshold is relaxed, the metrics gradually transition toward the full dataset average, confirming that our posterior scale variance is aligned with accuracy. Notably, when the strongest baselines (MoGe-2 and UniK3D) are evaluated on the same accepted subsets at each threshold, their performance weakly correlates with the threshold, demonstrating that the posterior scale variance is a good measure of physical scale grounding quality obtained from accidental rulers, which only our method uses.

\paragraph{Quantitative evaluation.}
We report monocular results in~\cref{tab:agent-monocular} and sequence results in~\cref{tab:agent-video}. We report results on both the accepted subsets ($7.1\%$ for monocular data and $18\%$ for videos) and the full evaluation datasets. For cases not accepted by the agent we fall back to using MoGe-2 for monocular depth, and DA3 for videos. %

The agent substantially improves accuracy on accepted cases for both monocular metric depth and for sequence data, despite estimating only a single scale per sequence. It also achieves state-of-the-art accuracy across the full evaluation sets, providing a small improvement due to the strict acceptance criterion.

\begin{table}[t]
\centering
\centering
\caption{
\textbf{Agentic monocular metric depth evaluation.}
We compare our agent pipeline with monocular metric depth models on the seven datasets in~\cref{tab:amortized-results}.
\textit{Accepted cases} evaluates all methods on the same 291 images (7.1\%) accepted by our pipeline.
\textit{All cases} evaluates on all images. 
\textit{General Harness} denotes Codex~\cite{openai2025codex} with Gemini 3.5 Flash.
We mark the \textbf{best} and \underline{second best} in each column. Darker green shading indicates better scores.
}
\label{tab:agent-monocular}
\label{tab:agent-harness-ablation}
\vspace{-5pt}
\begingroup
\definecolor{scorebest}{rgb}{0.65,0.85,0.70}
\scriptsize
\setlength{\tabcolsep}{3pt}
\renewcommand{\arraystretch}{1.2}
\newlength{\agentmonocularmetricwidth}
\settowidth{\agentmonocularmetricwidth}{AbsRel $\downarrow$}
\addtolength{\agentmonocularmetricwidth}{1.5pt}
\newlength{\agentmonocularmethodwidth}
\setlength{\agentmonocularmethodwidth}{\dimexpr\columnwidth-10\tabcolsep-4\agentmonocularmetricwidth\relax}
\resizebox{\columnwidth}{!}{%
\begin{tabular}{>{\raggedright\arraybackslash}m{\agentmonocularmethodwidth}*{4}{>{\centering\arraybackslash}m{\agentmonocularmetricwidth}}}
\toprule
\multirow{2}{*}[-\dimexpr(\aboverulesep+\belowrulesep+\cmidrulewidth)/2\relax]{Method} & \multicolumn{2}{c}{Accepted cases} & \multicolumn{2}{c}{All cases} \\
\cmidrule(lr){2-3} \cmidrule(lr){4-5}
 & AbsRel $\downarrow$ & $\delta_1$ $\uparrow$ & AbsRel $\downarrow$ & $\delta_1$ $\uparrow$ \\
\midrule
ZoeDepth~\cite{bhat2023zoedepth} & \cellcolor{scorebest!0.00!white}40.13 & \cellcolor{scorebest!0.00!white}57.98 & \cellcolor{scorebest!0.00!white}35.54 & \cellcolor{scorebest!0.00!white}57.61 \\
Depth Pro~\cite{bochkovskii2025depthpro} & \cellcolor{scorebest!8.44!white}18.18 & \cellcolor{scorebest!1.64!white}66.03 & \cellcolor{scorebest!7.55!white}23.92 & \cellcolor{scorebest!1.04!white}62.70 \\
UniDepthV1~\cite{piccinelli2024unidepth} & \cellcolor{scorebest!9.60!white}17.56 & \cellcolor{scorebest!10.87!white}74.00 & \cellcolor{scorebest!13.09!white}22.09 & \cellcolor{scorebest!10.63!white}69.21 \\
Depth Anything 3~\cite{lin2026depthanything3} & \cellcolor{scorebest!29.30!white}12.10 & \cellcolor{scorebest!33.28!white}82.63 & \cellcolor{scorebest!68.74!white}15.55 & \cellcolor{scorebest!26.71!white}73.93 \\
MoGe-3~\cite{kong2026moge3} & \cellcolor{scorebest!29.30!white}12.10 & \cellcolor{scorebest!43.98!white}85.53 & \cellcolor{scorebest!83.74!white}14.70 & \cellcolor{scorebest!43.05!white}77.18 \\
UniDepthV2~\cite{piccinelli2026unidepthv2} & \cellcolor{scorebest!31.97!white}11.68 & \cellcolor{scorebest!51.91!white}87.44 & \cellcolor{scorebest!26.39!white}19.49 & \cellcolor{scorebest!46.02!white}77.69 \\
UniK3D~\cite{piccinelli2025unik3d} & \cellcolor{scorebest!34.75!white}11.28 & \cellcolor{scorebest!68.96!white}\underline{91.08} & \cellcolor{scorebest!82.20!white}14.78 & \cellcolor{scorebest!100.00!white}\textbf{84.86} \\
MoGe-2~\cite{wang2025moge2} & \cellcolor{scorebest!35.87!white}\underline{11.13} & \cellcolor{scorebest!45.14!white}85.82 & \cellcolor{scorebest!90.57!white}\underline{14.36} & \cellcolor{scorebest!59.74!white}79.83 \\
\midrule
General Harness~\cite{openai2025codex} & \cellcolor{scorebest!26.82!white}12.53 & \cellcolor{scorebest!28.23!white}81.08 & \cellcolor{scorebest!16.15!white}21.34 & \cellcolor{scorebest!2.70!white}64.71 \\
\midrule
Ours & \cellcolor{scorebest!100.00!white}\textbf{6.60} & \cellcolor{scorebest!100.00!white}\textbf{96.67} & \cellcolor{scorebest!100.00!white}\textbf{13.93} & \cellcolor{scorebest!67.36!white}\underline{80.90} \\
\bottomrule
\end{tabular}}
\endgroup
\vspace{-5pt}

\par\bigskip
\centering
\caption{\textbf{Agentic video metric depth evaluation.}
We compare our agent pipeline with video metric depth models on 111 clips from five datasets (10 frames each, not providing intrinsics).
\textit{Accepted cases} evaluates all methods on the same 20 clips accepted by our agent (18\% acceptance rate).
\textit{All cases} evaluates the results on all videos.
We mark the \textbf{best} and \underline{second best} in each column. Darker green shading indicates better scores.}
\label{tab:agent-video}
\vspace{-5pt}
\begingroup
\definecolor{scorebest}{rgb}{0.65,0.85,0.70}
\scriptsize
\setlength{\tabcolsep}{3pt}
\renewcommand{\arraystretch}{1.2}
\newlength{\agentvideometricwidth}
\settowidth{\agentvideometricwidth}{AbsRel $\downarrow$}
\addtolength{\agentvideometricwidth}{1.5pt}
\newlength{\agentvideomethodwidth}
\setlength{\agentvideomethodwidth}{\dimexpr\columnwidth-10\tabcolsep-4\agentvideometricwidth\relax}
\resizebox{\columnwidth}{!}{%
\begin{tabular}{>{\raggedright\arraybackslash}m{\agentvideomethodwidth}*{4}{>{\centering\arraybackslash}m{\agentvideometricwidth}}}
\toprule
\multirow{2}{*}[-\dimexpr(\aboverulesep+\belowrulesep+\cmidrulewidth)/2\relax]{Method} & \multicolumn{2}{c}{Accepted cases} & \multicolumn{2}{c}{All cases} \\
\cmidrule(lr){2-3} \cmidrule(lr){4-5}
 & AbsRel $\downarrow$ & $\delta_1$ $\uparrow$ & AbsRel $\downarrow$ & $\delta_1$ $\uparrow$ \\
\midrule
MapAnything~\cite{keetha2026mapanything} & \cellcolor{scorebest!0.00!white}28.54 & \cellcolor{scorebest!0.14!white}60.17 & \cellcolor{scorebest!0.00!white}38.35 & \cellcolor{scorebest!0.93!white}59.84 \\
ViPE~\cite{huang2025vipe} & \cellcolor{scorebest!0.00!white}28.25 & \cellcolor{scorebest!0.00!white}56.58 & \cellcolor{scorebest!5.47!white}21.81 & \cellcolor{scorebest!5.75!white}65.57 \\
Video Depth Anything~\cite{chen2025videodepthanything} & \cellcolor{scorebest!0.00!white}27.20 & \cellcolor{scorebest!0.05!white}59.14 & \cellcolor{scorebest!0.69!white}28.90 & \cellcolor{scorebest!0.00!white}53.63 \\
VeloDepth~\cite{piccinelli2026velodepth} & \cellcolor{scorebest!3.29!white}17.34 & \cellcolor{scorebest!2.50!white}66.48 & \cellcolor{scorebest!12.57!white}18.21 & \cellcolor{scorebest!16.36!white}71.31 \\
TTT3R~\cite{chen2026ttt3r} & \cellcolor{scorebest!3.33!white}17.31 & \cellcolor{scorebest!5.51!white}69.79 & \cellcolor{scorebest!21.86!white}15.66 & \cellcolor{scorebest!34.09!white}77.17 \\
CUT3R~\cite{wang2025cut3r} & \cellcolor{scorebest!3.74!white}16.97 & \cellcolor{scorebest!5.54!white}69.81 & \cellcolor{scorebest!23.35!white}15.35 & \cellcolor{scorebest!37.11!white}77.98 \\
Mem3R~\cite{liu2026mem3r} & \cellcolor{scorebest!4.85!white}16.19 & \cellcolor{scorebest!9.18!white}72.56 & \cellcolor{scorebest!27.22!white}14.63 & \cellcolor{scorebest!42.09!white}\underline{79.24} \\
Depth Anything 3~\cite{lin2026depthanything3} & \cellcolor{scorebest!21.48!white}\underline{11.25} & \cellcolor{scorebest!10.19!white}\underline{73.20} & \cellcolor{scorebest!50.90!white}\underline{11.70} & \cellcolor{scorebest!34.86!white}77.38 \\
\midrule
Ours & \cellcolor{scorebest!100.00!white}\textbf{6.03} & \cellcolor{scorebest!100.00!white}\textbf{98.20} & \cellcolor{scorebest!100.00!white}\textbf{8.67} & \cellcolor{scorebest!100.00!white}\textbf{90.29} \\
\bottomrule
\end{tabular}}
\endgroup
\vspace{-9pt}

\end{table}

\paragraph{Agent pipeline ablation.}
To verify the effectiveness of our pipeline design, we compare it with a general off-the-shelf agent Codex~\cite{openai2025codex} using Gemini 3.5 Flash~\cite{googledeepmind2026gemini35flash} as an agent baseline.
We provide a single prompt instructing the agent to identify candidate objects, measure their relative dimensions, and retrieve online size evidence to estimate metric scale.
Since the baseline returns an estimate for every case accepted by our pipeline, we report its results on accepted cases as well as the full evaluation set.
\cref{tab:agent-monocular} shows that the general harness performs substantially worse than our pipeline. See additional ablations in the supplementary material.

\section{Conclusion}
\label{sec:conclusion}

We presented an agentic pipeline that recovers metric scale using accidental rulers in images and videos.
By extracting relative 3D object dimensions and grounding them in real-world physical size distributions retrieved online, our pipeline obtains accurate metric depth.
Using this pipeline, we curated RulerDepth-100K and used it to train \modelname{}, an amortized monocular metric depth estimator.
Extensive experiments show that \modelname{} significantly outperforms existing methods across seven public metric depth benchmarks on average.
We also show that the agent pipeline produces accurate metric scale by evaluating it directly.
More broadly, these results demonstrate a promising direction: using vision-language models as autonomous data engines can overcome the long-standing scarcity of real-world 3D supervision.

\section*{Acknowledgments}
We thank Hadi Alzayer, Kyle Genova, Bharath Raj Nagoor Kani, Janne Kontkanen, Andrew Liu, Benlin Liu, Alexander Raistrick, Stanislaw Szymanowicz, Jeff Tan, and Haochen Wang for helpful discussions and feedback.

{
\small
\bibliographystyle{ieeenat_fullname}
\bibliography{ref}
}

\clearpage
\setcounter{figure}{0}
\setcounter{table}{0}
\setcounter{equation}{0}
\renewcommand{\thefigure}{S\arabic{figure}}
\renewcommand{\thetable}{S\arabic{table}}
\renewcommand{\theequation}{S\arabic{equation}}
\twocolumn[{%
\begin{center}
{\Large \bf MAGE: \modelfullname{} using Accidental Rulers\\
{\large -- Supplementary Material --}\par}
\vspace*{24pt}
\end{center}
}]
\noindent In the supplementary material, we provide implementation details for the agentic pipeline, our dataset RulerDepth-100K, and feed-forward model \modelname{}, together with their evaluation settings.
We then report detailed benchmark results, additional qualitative results, agent trajectories, and ablations.
Finally, we show applications of metric scale and discuss limitations and future work.
For more results with interactive 3D visualizations, check out our project page at \url{https://guangzhaohe.com/mage}.

\addtocontents{toc}{\protect\setcounter{tocdepth}{2}}
\tableofcontents
\appendix
\makeatletter
\let\@outputdblcol\arxiv@kernel@outputdblcol
\let\@specialoutput\arxiv@kernel@specialoutput
\global\output=\arxiv@kernel@output
\savingvdiscards=\z@
\let\@addtocurcol\arxiv@flafter@addtocurcol
\let\arxiv@section\section
\renewcommand{\section}{\FloatBarrier\arxiv@section}
\makeatother
\section{Additional details}
\label{app:details}

\subsection{Agentic pipeline}
\label{app:agent-implementation}

We expand on the details of each stage of the scale estimation pipeline in Sec.~4 of the main paper, from identifying candidate accidental rulers, to labeling their endpoints and measuring their relative sizes, to retrieving their size distributions online, and finally to applying the MAP estimator to obtain the underlying scale.

\subsubsection{Identifying candidate accidental rulers}

\begin{figure}[t]
  \centering
  \includegraphics[width=\linewidth]{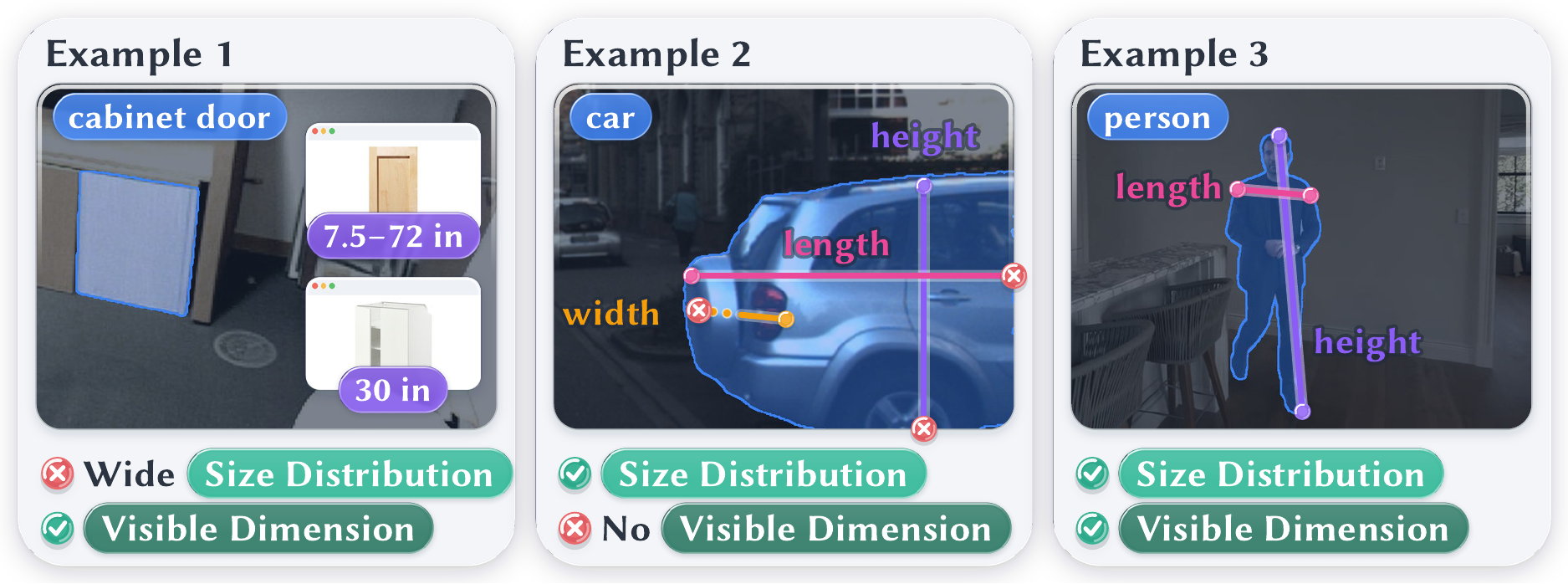}
  \caption{\textbf{Identifying candidate accidental rulers.}
  An object dimension used as an accidental ruler must be fully visible in the image and have a retrievable metric size distribution, so that its relative size can be measured from the relative depth map and used to connect to metric scale.
  In Example 1, the cabinet door height and width are visible, but the wide range of possible sizes makes its size distribution uninformative.
  In Example 2, the car has a known size, but all of its dimensions are cut off or occluded.
  In Example 3, the person's height is fully visible, and population statistics provide a reliable size distribution, satisfying both requirements.
  }
  \label{fig:probe-selection}
\end{figure}

\paragraph{Candidate object proposals and verification.}
A VLM first inspects the image to propose object categories with potential searchable size distributions and visible dimensions (\cref{fig:probe-selection}).
We pass each distinct category to SAM 3~\cite{carion2026sam3} to obtain instance masks, bounding boxes, and confidence scores.
Since SAM 3 returns every instance that matches a category, it can include more objects than intended.
A separate VLM call therefore reviews each instance in the full image with its tight bounding box overlaid.
This call returns an object name and a detailed description for the instance, and decides whether it has a measurable dimension.
Different category prompts can also identify the same physical object.
To remove these duplicates, we sort the retained masks by SAM 3 confidence and discard a mask if its IoU with an already retained mask is at least $0.8$.

\paragraph{Associating observations across frames.}
For video or multi-frame inputs, we associate repeated observations of the same object into one object track, which gives a more stable estimate of its relative size and avoids retrieving its size distributions multiple times.
For each pair of frames, RoMa V2~\cite{edstedt2026romav2} supplies dense correspondences in both directions.
We warp each instance mask from one frame to the other using these correspondences, and keep only warped pixels whose correspondences in the two directions agree within one pixel.
We then compute the IoU of each warped mask with every instance mask in the other frame.
Within each pair of frames, Hungarian matching~\cite{kuhn1955hungarian} finds the one-to-one instance assignment that maximizes the total IoU, and we discard matches with IoU smaller than $0.3$.
Finally, we use the matches from all pairs of frames to group the instances into object tracks.
We add matches to the tracks in decreasing order of IoU and skip any match that would place two instances from the same frame in one track, since an object appears at most once in each frame.

\subsubsection{Measuring relative sizes}

\paragraph{Relative geometry.}
After identifying candidate accidental rulers, we measure their relative sizes from relative scene geometry, \ie, relative depth and camera intrinsics.
The agent only requires a relative depth map, camera intrinsics, and a depth validity mask that marks reliable pixels, so it does not depend on which model provides this geometry.

\paragraph{Endpoint proposals.}
To turn endpoint labeling into a selection task, we sample candidate keypoints on the boundary contour of the SAM 3 mask.
We detect Harris corners~\cite{harris1988combined} on the mask and move each corner to the nearest point of the boundary contour.
When two corners lie closer than a minimum spacing along the contour, we keep only the corner with the higher Harris score.
We then fill the gaps between consecutive corners with uniformly spaced points, increasing the spacing when needed so that each object has at most 64 candidate keypoints.
Because depth is often invalid on the object boundary, we move each candidate keypoint to the nearest pixel with valid depth inside the object mask within five pixels, and remove it if no such pixel exists.
The prompt shows the numbered candidate keypoints on a crop that highlights the object, together with a second view of the same crop with the background removed.
The VLM selects two indices separately for height, width, and length, or declines a dimension that is not fully visible.

\paragraph{Endpoint verification.}
To further reduce labeling errors, we verify each selected pair of candidate keypoints before using it as an accidental ruler.
First, the VLM inspects the segment drawn on the image and checks that it is fully visible and measures the intended dimension.
We then require both endpoints to lie more than five pixels from the image border, since an endpoint at the border may mark where the frame cuts the object off rather than the end of the object.
Next, we check that the segment spans the full extent of the object in 3D.
We unproject the object mask, eroded by three pixels to reduce boundary depth errors, and skip this check when fewer than 200 of its pixels have valid depth.
Let $Y_\text{start}$ and $Y_\text{end}$ denote the unprojected endpoints, $y=\|Y_\text{start}-Y_\text{end}\|_2$, and $u=(Y_\text{end}-Y_\text{start})/y$.
For each object point $P$, its projection onto the segment direction must satisfy:
\begin{equation}
    -0.15y \leq (P-Y_\text{start})^\top u \leq 1.15y.
    \label{eq:supp-extent}
\end{equation}
When any of these checks fails, the reason is returned to the VLM, which can revise its selection up to five times per dimension.
The VLM then inspects each remaining dimension across multiple viewpoints, as described in the main paper.
For each dimension, it receives the object crop together with front, side, and oblique renders of the object point cloud with the segment, and verifies that the endpoints are on the boundaries of the object.
If they are not, the dimension is removed.
Finally, if several dimensions of an object pass, we require them to be mutually orthogonal in 3D, within $25^\circ$ of $90^\circ$.
We remove conflicting dimensions, and the VLM decides which one to keep when the angles alone are ambiguous.
When exactly one of three pairs is orthogonal, we remove the dimension outside this pair. In all other conflicts, the angles do not reveal which dimension is wrong, so the VLM sees the conflicting segments with their pairwise angles and keeps only one of them.

\paragraph{Relative measurements.}
For each retained endpoint, we sample its depth at the nearest valid depth pixel and unproject it with the input intrinsics.
The distance between the two endpoints gives the relative dimension $y_i$.
We drop measurements whose endpoints have nonpositive or nonfinite depth.

\subsubsection{Retrieving size distributions}

\paragraph{Choosing the frame for retrieval.}
For a single image, we retrieve size distributions from the image itself.
For video or multi-frame inputs, an object track contains several observations of the same object, but we retrieve its size distributions only once per track for efficiency.
We use the observation in which the object appears largest and least blurred, since such a view shows the most detail for identifying the object.
For each observation, we measure the object size as the number of pixels in its SAM 3 mask, and the sharpness as the variance of the image Laplacian over these pixels, which is low for blurred images.
To compress large differences between observations, we replace each measure with the logarithm of one plus its value and rescale it to $[0,1]$ across the observations of the track.
We average the two rescaled values and choose the observation with the highest average whose mask does not touch the image border, since such a mask may show only part of the object.
If every mask in the track touches the border, we do not retrieve size distributions for that track.

\paragraph{Classifying the size distribution.}
Using the frame chosen above, the VLM classifies each object into one of the three distribution types in Sec.~3.1 of the main paper: objects with known sizes, objects with known distributions, and objects with sample-based distributions.
It then retrieves the parameters of that distribution.
It sees the object crop and the full image, together with the object name and description from the identification stage.
To find documented sizes, it uses Google Search in addition to its prior knowledge.
An object has a known size when the VLM can identify its exact model, or when it is a standard item with documented dimensions.
If the identified model comes in a handful of documented sizes that cannot be told apart in the image, such as a laptop model, the VLM returns every documented variant.
Each variant keeps its own height, width, and length, so that no variant mixes dimensions from different objects.
An object has a known distribution when a documented distribution applies to it, such as adult height, and the VLM returns its log-normal parameters, either directly or derived from the reported statistics.
If neither applies, the object has a sample-based distribution, and we collect comparable examples with reverse image search as described next.

\paragraph{Collecting examples for sample-based distributions.}
For an object with a sample-based distribution, we query the Google Images reverse image search tool with its crop and keep up to 20 candidate URLs.
The VLM then reviews each candidate independently, comparing the object crop with the image downloaded from the candidate page.
It accepts a candidate only if the page shows a comparable object and states a fixed physical size for it, so a candidate whose image cannot be downloaded or whose page gives no usable size contributes no sample.
For each accepted candidate, the VLM returns the size of each dimension in meters together with the URL of the page that states it, the name of the item, and the original size text.
We check that every returned number is a valid size with a source URL, and a candidate that fails this check contributes no sample.
We collect the accepted sizes separately for height, width, and length, and fit the sample-based distribution of a dimension only when it has at least two samples.

\subsubsection{Estimating metric scale}

\paragraph{Likelihood of each measurement.}
Following Sec.~3 of the main paper, each relative size $y_i$ and its size distribution $q_i$ give the likelihood $q_i(\theta+\log y_i)$ over the log scale $\theta$.
This likelihood peaks at the scale proposal $c_i$, the location of $q_i$ minus $\log y_i$, \ie, $c_i=\log L_i-\log y_i$ for known sizes and known distributions, and $c_i=\mu_i-\log y_i$ for sample-based distributions.
Since $y_i$ is itself measured with error, we add a measurement noise of $0.08$ in quadrature to the scale of every distribution.
For known sizes, the retrieved size itself has no spread, so $q_i$ is a Student's $t$-distribution whose scale $\lambda_0=0.08$ is this noise, with $\nu_0=4$ degrees of freedom.
Known distributions keep their log-normal form, and sample-based distributions keep the Student's $t$ form of Sec.~3.1 of the main paper, both widened by this noise.
Endpoint localization adds a second error.
For a segment that spans $\ell_i$ pixels, an error of $\sigma_{\rm px}=1$ pixel at each endpoint changes $\log y_i$ by about $\sqrt{2}\sigma_{\rm px}/\ell_i$, which we also add in quadrature, so short segments give less precise evidence.

\paragraph{Rejecting inconsistent measurements.}
As in the main paper, we use RANSAC~\cite{fischler1981random} to reject measurements that disagree with the others, for example because of a wrong size distribution or relative measurement.
RANSAC operates on the scale proposals $c_i$, and each proposal in turn serves as a hypothesis.
A proposal is an inlier when it lies within a scale ratio of $1.1$ of the hypothesis, where the tolerance in log space is widened in quadrature by twice the endpoint term of the measurement.
We keep the hypothesis with the most inliers, break ties by the smaller residual error, and refine it using its inliers.
With fewer than four measurements, we keep all of them.
For video or multi-frame inputs, the same dimension of an object track is often measured in several frames.
We combine these measurements into one relative size $\bar y_i$, the geometric mean of its inliers, so that repeated observations do not count the same size distribution several times.

\paragraph{Numerical optimization.}
With the uniform prior used in the main paper, the MAP estimator reduces to maximizing the likelihood of the retained measurements:
\begin{equation}
    \theta^*=\arg\max_\theta\sum_{i\in\mathcal I}
    \log \widetilde q_i(\theta+\log \bar y_i),
\end{equation}
where $\mathcal I$ indexes the retained dimensions of all object tracks and $\widetilde q_i$ is the size distribution widened by the measurement noise.
Because the objective has no closed-form solution, we first evaluate it on a grid of 6,001 evenly spaced values of $\theta$, covering scales from $10^{-3}$ to $10^3$.
We then refine the best grid point with golden-section search, also run gradient-based optimization from other promising grid points, and keep the solution with the highest likelihood.
The final scale is $s^*=\exp(\theta^*)$.

\paragraph{Global scale without shift.}
We estimate a single global scale because the relative depth models we use predict 3D geometry that is accurate up to an unknown scale with no depth shift, as discussed in Sec.~3 of the main paper.
Each accidental ruler constrains only one number, the ratio between its metric and relative sizes, so a few rulers can determine a global scale but not a shift or a spatially varying correction reliably.

\subsection{RulerDepth-100K}
\label{app:dataset-details}

\paragraph{Source data.}
We construct RulerDepth-100K from five video and multi-view sources: EPIC-KITCHENS~\cite{damen2022epickitchens}, HD-EPIC~\cite{perrett2025hdepic}, Ego-Exo4D~\cite{grauman2024egoexo4d}, DL3DV-10K~\cite{ling2024dl3dv}, and SpatialVID~\cite{wang2026spatialvid}.
After filtering, we obtain about 2.3 million clips.
We label a single target frame of each clip to build the monocular dataset.
We choose a target frame that contains many distinct objects.
To find it, we sample up to 20 frames at half-second intervals, segment each with CropFormer~\cite{qilu2023high}, and count the nonempty regions with confidence at least $0.5$.
We choose the frame with the most regions, and break ties in favor of the frame closest to the middle of the sampled frames.
We then extract a temporal window around the target frame to recover clean relative depth, and prune scenes with severe geometric disagreement.

\paragraph{Custom geometry estimation pipeline.}
We obtain relative depth and camera intrinsics with a custom geometry estimation pipeline.
VGGT-$\Omega$~\cite{wang2026vggtomega} predicts the relative depth from the frames of the temporal window, and Depth Anything 3~\cite{lin2026depthanything3} predicts the camera intrinsics.
To improve the local shape of the VGGT-$\Omega$ depth, we refine it with the MoGe-3~\cite{kong2026moge3} refinement network.
We first align the VGGT-$\Omega$ depth to the MoGe-3 depth prediction for the same frame on pixels where both are valid.
We then apply three refinement steps conditioned on MoGe-3 image features, and invert the same alignment to return to the VGGT-$\Omega$ depth coordinates.
We then filter unreliable depth to obtain the depth validity mask.
We first discard pixels that MoGe-3 marks as invalid, with validity probability at most $0.5$.
We then discard pixels whose depth lies more than 2.5 standard deviations from the mean depth of the frame.
Within a $5\times5$ neighborhood, we discard pixels that differ from the local median depth by more than $30\%$.
To remove depth discontinuities, we discard pixels where the depth changes by more than $6.25\%$ of its value per pixel.
We also discard isolated pixels, which have fewer than five valid pixels in their $3\times3$ window, counting the pixel itself.
The remaining depth is smoothed with a bilateral filter that uses only valid neighbors.
Finally, we unproject the remaining pixels to 3D, discard points with depth of at least 120 in the units of the predicted depth, and remove statistical outliers.
A point is an outlier if its mean distance to its 30 nearest neighbors exceeds the average of this distance over all points by more than one standard deviation of this distance.

\paragraph{Dataset curation.}
The agent produces a metric depth label for 460,930 of the processed target frames.
We rank these frames by the posterior variance of the log scale and keep the 100,000 frames with the lowest variance as RulerDepth-100K.
SpatialVID provides almost all frames, since it contains by far the most clips.
SpatialVID itself is highly diverse, with in-the-wild Internet videos of many indoor and outdoor scenes.
The data scaling experiment in \cref{app:data-scaling} samples subsets of the fixed RulerDepth-100K, so the label quality stays the same as the amount of data grows.

\begin{figure*}[t]
  \centering
  \includegraphics[width=\linewidth]{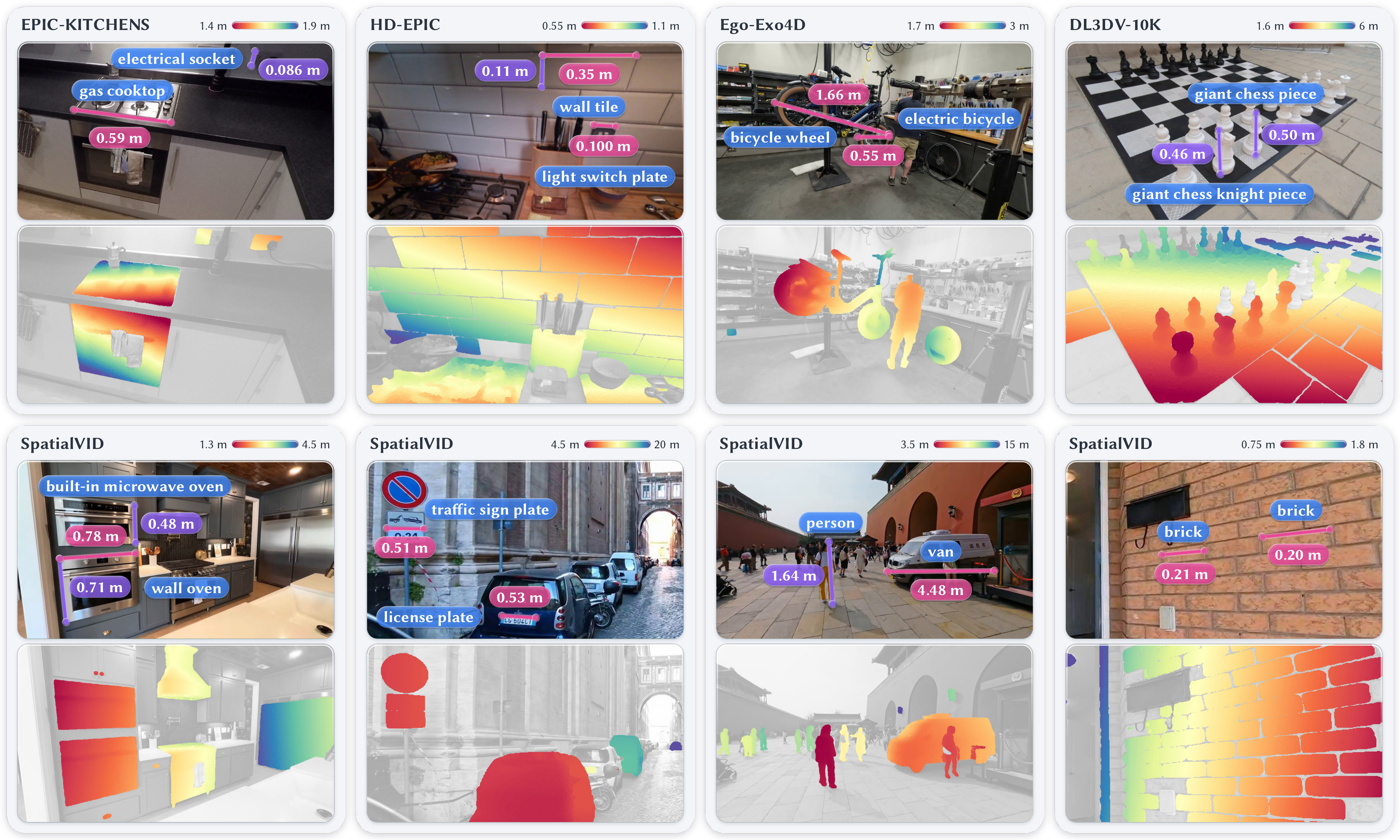}
  \caption{\textbf{Examples from RulerDepth-100K}, one or more from each of the five sources.
  Lines mark some of the accidental rulers that support the label.
  Blue pills give the object names, and the other pills give the length of each ruler in the metric label.
  Below each frame, the metric depth label is shown on the segmented objects, with colors encoding log depth from red (near) to blue (far).}
  \label{fig:supp-dataset-examples}
\end{figure*}

\paragraph{Dataset examples and statistics.}
RulerDepth-100K contains 100,000 frames from 92,137 videos (\cref{fig:supp-dataset-examples}).
SpatialVID provides 99,230 of them, DL3DV-10K 338, Ego-Exo4D 336, HD-EPIC 82, and EPIC-KITCHENS 14.
Their labels rely on 393,344 accidental rulers.
The posterior standard deviation of the scale has a median of $1.62\%$ and a maximum of $2.02\%$.
The rulers belong to 3,487 distinct object categories.
Their lengths have a median of 0.36\,m, and $98\%$ of them lie between 5.7\,cm and 4.43\,m.
They include tabletop items, such as a coffee machine (0.111\,m), a passata bottle (0.195\,m), and a chef's knife (0.330\,m).
They also include standardized fixtures, such as a 3-gang switch plate (0.114\,m) and bricks, and street-scale objects, such as license plates, traffic signs, an electric bicycle (1.702\,m), and a Toyota RAV4 SUV (4.625\,m).

\subsection{\modelname{}}
\label{app:model-details}

\paragraph{Model architecture details.}
As described in Sec.~5.2 of the main paper, we initialize \modelname{} from the MoGe-3 ViT-L checkpoint and copy the pretrained DINOv2 backbone into a separate scale branch.
Only this scale branch backbone is trained.
The geometry branch, the refinement network, and the scale prediction head stay frozen, and the frozen scale head passes gradients back to the trained backbone.
The scale head predicts a single scale for each image.
\modelname{} therefore learns metric scale from our labels while keeping the relative geometry of MoGe-3 unchanged.
Freezing the geometry isolates the effect of the scale labels, since \modelname{} and MoGe-3 then predict the same relative depth and differ only in their predicted scale.
At inference, the predicted scale multiplies the relative 3D points to give metric points.

\paragraph{Loss details.}
For each training image, the label scale $s_i^*$ aligns the relative point map predicted by the frozen geometry branch with the metric point map labeled by the agent.
To compute it, we align the two point maps on the valid pixels at $96\times96$ resolution.
We train with the weighted loss of Sec.~5.2 of the main paper.

\paragraph{Training details.}
We train the scale branch with AdamW~\cite{loshchilov2019decoupled}.
We train on one node with eight B40 GPUs, with four images per GPU and six gradient accumulation steps, for an effective batch size of 192 and 1,700 optimizer steps with seed zero.
The learning rate of $1.12\times10^{-6}$ warms up linearly over 95 steps, stays constant until step 550, and then follows a cosine decay over 1,075 steps to $2\%$ of its peak, where it stays for the remaining 75 steps.
We sample the training frames from SpatialVID, DL3DV-10K, Ego-Exo4D, HD-EPIC, and EPIC-KITCHENS with weights of $94.15\%$, $2.55\%$, $2.05\%$, $1.00\%$, and $0.25\%$.
For augmentation, we use color jittering, JPEG compression, and blurring, together with random crops whose aspect ratio is drawn log-uniformly from $[1.15, 3.45]$, and we use between 3,150 and 3,600 image tokens.

\subsection{Agent experiment details}
\label{app:agent-eval}

\subsubsection{Implementation details}
\paragraph{Settings.}
All main agent experiments use Gemini 3.5 Flash~\cite{googledeepmind2026gemini35flash}, and we rerun any case whose response reports a different model version.
Deformable objects, such as pillows, bags, clothing, and plants, are not used.
As with the general harness, the agent must not identify the dataset or use any dataset-specific information.

\paragraph{Runtime and cost.}
On the 4,108 monocular evaluation images, the agent makes 74 Gemini 3.5 Flash calls per image on average, and 104 calls on the images it accepts.
Each image uses 0.30M input tokens and 0.11M output tokens, including thinking tokens, and 2.2 Google Search queries on average.
At the list price of Gemini 3.5 Flash, \$1.50 per million input tokens and \$9.00 per million output tokens, this costs about \$1.44 per image, as no input tokens were served from the context cache.
This cost is paid only once, when an image is labeled, and \modelname{} then predicts metric depth without the agent or any API calls.
Open-weight VLMs have also improved quickly, and could run the agent without API costs.
Excluding the Gemini calls, processing one image takes 11\,s at the median and 32\,s on average on one H100 GPU.
At the median, identifying candidate accidental rulers takes 2\,s including SAM~3 segmentation, measuring relative sizes 6\,s, retrieving size distributions 0.6\,s, and estimating the metric scale 0.3\,s.

\subsubsection{Evaluation data and metrics}
\label{app:agent-eval-data}
\paragraph{Evaluation data.}
The monocular setting uses the same 4,108 images and ground truth as~Tab.~1 of the main paper: Bonn~\cite{palazzolo2019refusion} (702), NYUv2~\cite{silberman2012nyuv2} (654), KITTI~\cite{geiger2012kitti} (652), ETH3D~\cite{schops2017eth3d} (454), DIODE~\cite{vasiljevic2019diode} (771), iBims-1~\cite{koch2019evaluation} (100), and HAMMER~\cite{jung2023geometry} (775).
The video setting uses 111 captured sequences: 26 from Bonn~\cite{palazzolo2019refusion}, 31 from TUM~\cite{sturm2012benchmark}, and 30 from ScanNetv2~\cite{dai2017scannet} from the VeloDepth evaluation release~\cite{piccinelli2026velodepth}, and 13 from KITTI~\cite{geiger2012kitti} and 11 from HAMMER~\cite{jung2023geometry} from the ViGeo release~\cite{yu2026vigeo}.
The ScanNetv2 sequences are a random sample of 30 of the 100 test scenes, and we exclude synthetic data such as Sintel~\cite{butler2012sintel}.
We rectify the distorted Bonn and TUM images, depth, and masks to a pinhole model, and keep the valid range of $(0, 10)$\,m of the release for Bonn, TUM, and ScanNetv2.
From each sequence, we take ten frames uniformly spaced within the first $\min(N,109)$ frames.
All methods receive only these RGB frames, without ground-truth intrinsics, poses, or depth.

\paragraph{Metrics.}
For each frame, we compute AbsRel $=\frac{1}{|\Omega|}\sum_{p\in\Omega}|\hat{d}_p/d_p-1|$ and $\delta_1$, the fraction of pixels with $\max(\hat{d}_p/d_p,\, d_p/\hat{d}_p)<1.25$, over the set $\Omega$ of pixels with valid ground truth, without scale or shift alignment.
Predictions are resized bilinearly to the ground-truth grid.

\subsubsection{Baselines}
\paragraph{Depth baselines.}
The monocular baselines are those of \cref{app:mage-eval}.
Each video baseline runs from its official repository with its default metric checkpoint and settings, on the ten frames of a clip as one sequence.
For MapAnything, we disable the output mask that blanks ambiguous pixels and depth edges, which would otherwise count as errors.

\paragraph{General harness baseline.}
The general harness runs Codex~\cite{openai2025codex} with Gemini 3.5 Flash on the same inputs as our agent: the RGB image, the relative depth map, its validity mask, and the estimated camera intrinsics.
Its prompt states that the depth is correct only up to one global scale and outlines the steps of our pipeline, but Codex decides by itself how to carry them out, using Python, image views, and web search answered by Google Search calls to the same model.
It must not identify the dataset or use any dataset-specific information.
We use its scale whenever it reports at least one measured object, and otherwise use the same fallback as our agent.

\subsection{\modelname{} experiment details}
\label{app:mage-eval}

\subsubsection{Implementation details}
\paragraph{Inference.}
We evaluate the main-result checkpoint of \modelname{} in FP32 at resolution level 9 with three geometry refinement steps.
Each model receives one RGB image without ground-truth camera intrinsics.

\subsubsection{Evaluation data and metrics}
\paragraph{Evaluation data.}
We use the 4,108 images of \cref{app:agent-eval-data}.
All methods receive the same preprocessed image and are scored on the same mask.

\paragraph{Metrics.}
We compute AbsRel and $\delta_1$ as in \cref{app:agent-eval-data}, without scale or shift alignment.
We report them on each dataset and as unweighted means over the seven datasets.

\subsubsection{Baselines}
\paragraph{Depth baselines.}
All baselines run from their public code with the official checkpoints and default inference, without camera intrinsics: ZoeDepth~\cite{bhat2023zoedepth} (NK), Depth Pro~\cite{bochkovskii2025depthpro}, UniDepthV1~\cite{piccinelli2024unidepth} and UniDepthV2~\cite{piccinelli2026unidepthv2} (ViT-L), UniK3D~\cite{piccinelli2025unik3d} (ViT-L, resolution level 9), Depth Anything 3~\cite{lin2026depthanything3} (DA3-Nested-Giant-Large v1.1), MoGe-2~\cite{wang2025moge2} (ViT-L with normals), and MoGe-3~\cite{kong2026moge3} (ViT-L).
MoGe-2 and MoGe-3 use the MoGe evaluation wrapper at resolution level 9 without the output mask, and MoGe-3 uses three refinement steps.
We exclude methods that require the ground-truth focal length, such as Metric3D v2~\cite{hu2024metric3dv2}, and methods that do not predict metric depth without alignment.

\section{Additional results and ablations}
\label{app:results}

\subsection{Per-dataset agent comparison}
\label{app:agent-per-dataset}
\begin{table*}[t]
\centering
\caption{\textbf{Per-dataset monocular agent comparison.} AbsRel and $\delta_1$ (\%) per dataset on the 291 images accepted by the agent, with the number of accepted images in parentheses. Overall is the unweighted mean over the seven datasets, as in Tab.~2 of the main paper. We mark the \textbf{best} and \underline{second best} in each column, and darker green marks better scores within each column.}
\label{tab:supp-agent-mono-per-dataset}
\begingroup
\definecolor{scorebest}{rgb}{0.65,0.85,0.70}
\scriptsize
\setlength{\tabcolsep}{3pt}
\renewcommand{\arraystretch}{1.15}
\resizebox{\textwidth}{!}{%
\begin{tabular}{l*{16}{c}}
\toprule
\multirow{2}{*}{Method} & \multicolumn{2}{c}{Overall} & \multicolumn{2}{c}{Bonn (1)} & \multicolumn{2}{c}{NYUv2 (21)} & \multicolumn{2}{c}{KITTI (111)} & \multicolumn{2}{c}{ETH3D (39)} & \multicolumn{2}{c}{DIODE (44)} & \multicolumn{2}{c}{iBims-1 (5)} & \multicolumn{2}{c}{HAMMER (70)} \\
\cmidrule(lr){2-3} \cmidrule(lr){4-5} \cmidrule(lr){6-7} \cmidrule(lr){8-9} \cmidrule(lr){10-11} \cmidrule(lr){12-13} \cmidrule(lr){14-15} \cmidrule(lr){16-17}
 & AbsRel $\downarrow$ & $\delta_1\uparrow$ & AbsRel $\downarrow$ & $\delta_1\uparrow$ & AbsRel $\downarrow$ & $\delta_1\uparrow$ & AbsRel $\downarrow$ & $\delta_1\uparrow$ & AbsRel $\downarrow$ & $\delta_1\uparrow$ & AbsRel $\downarrow$ & $\delta_1\uparrow$ & AbsRel $\downarrow$ & $\delta_1\uparrow$ & AbsRel $\downarrow$ & $\delta_1\uparrow$ \\
\midrule
ZoeDepth~\cite{bhat2023zoedepth} & \cellcolor{scorebest!0.00!white}40.13 & \cellcolor{scorebest!0.00!white}57.98 & \cellcolor{scorebest!0.00!white}16.36 & \cellcolor{scorebest!0.00!white}94.39 & \cellcolor{scorebest!5.08!white}13.61 & \cellcolor{scorebest!29.07!white}87.80 & \cellcolor{scorebest!1.76!white}17.70 & \cellcolor{scorebest!75.17!white}85.70 & \cellcolor{scorebest!0.00!white}70.79 & \cellcolor{scorebest!0.49!white}27.33 & \cellcolor{scorebest!0.00!white}32.45 & \cellcolor{scorebest!0.00!white}43.40 & \cellcolor{scorebest!3.48!white}13.94 & \cellcolor{scorebest!3.17!white}67.17 & \cellcolor{scorebest!0.00!white}116.02 & \cellcolor{scorebest!0.00!white}0.05  \\
Depth Pro~\cite{bochkovskii2025depthpro} & \cellcolor{scorebest!8.44!white}18.18 & \cellcolor{scorebest!1.64!white}66.03 & \cellcolor{scorebest!36.48!white}\underline{4.48} & \cellcolor{scorebest!100.00!white}\textbf{99.74} & \cellcolor{scorebest!0.38!white}15.83 & \cellcolor{scorebest!5.65!white}81.56 & \cellcolor{scorebest!0.40!white}21.41 & \cellcolor{scorebest!10.87!white}44.55 & \cellcolor{scorebest!4.66!white}28.41 & \cellcolor{scorebest!3.24!white}34.45 & \cellcolor{scorebest!6.92!white}18.26 & \cellcolor{scorebest!9.62!white}61.53 & \cellcolor{scorebest!43.11!white}6.63 & \cellcolor{scorebest!88.39!white}97.36 & \cellcolor{scorebest!7.90!white}32.27 & \cellcolor{scorebest!70.83!white}43.03  \\
UniDepthV1~\cite{piccinelli2024unidepth} & \cellcolor{scorebest!9.60!white}17.56 & \cellcolor{scorebest!10.87!white}74.00 & \cellcolor{scorebest!9.91!white}7.07 & \cellcolor{scorebest!91.00!white}\underline{99.57} & \cellcolor{scorebest!60.91!white}9.72 & \cellcolor{scorebest!72.56!white}\underline{93.46} & \cellcolor{scorebest!100.00!white}\textbf{4.39} & \cellcolor{scorebest!100.00!white}\textbf{98.33} & \cellcolor{scorebest!0.73!white}43.23 & \cellcolor{scorebest!0.00!white}20.95 & \cellcolor{scorebest!54.90!white}\underline{10.31} & \cellcolor{scorebest!87.95!white}\underline{90.05} & \cellcolor{scorebest!0.00!white}24.54 & \cellcolor{scorebest!0.00!white}55.96 & \cellcolor{scorebest!15.12!white}23.69 & \cellcolor{scorebest!81.60!white}59.64  \\
Depth Anything 3~\cite{lin2026depthanything3} & \cellcolor{scorebest!29.30!white}12.10 & \cellcolor{scorebest!33.28!white}82.63 & \cellcolor{scorebest!30.17!white}4.85 & \cellcolor{scorebest!81.59!white}99.38 & \cellcolor{scorebest!100.00!white}\textbf{8.73} & \cellcolor{scorebest!38.67!white}89.35 & \cellcolor{scorebest!0.00!white}28.91 & \cellcolor{scorebest!0.00!white}21.62 & \cellcolor{scorebest!34.43!white}11.96 & \cellcolor{scorebest!84.74!white}91.76 & \cellcolor{scorebest!51.27!white}10.58 & \cellcolor{scorebest!78.31!white}87.59 & \cellcolor{scorebest!61.37!white}\underline{5.63} & \cellcolor{scorebest!99.69!white}\underline{99.59} & \cellcolor{scorebest!35.48!white}14.05 & \cellcolor{scorebest!96.27!white}89.10  \\
MoGe-3~\cite{kong2026moge3} & \cellcolor{scorebest!29.30!white}12.10 & \cellcolor{scorebest!43.98!white}85.53 & \cellcolor{scorebest!5.00!white}8.39 & \cellcolor{scorebest!86.96!white}99.49 & \cellcolor{scorebest!15.59!white}12.09 & \cellcolor{scorebest!20.52!white}86.13 & \cellcolor{scorebest!1.24!white}18.68 & \cellcolor{scorebest!32.40!white}61.19 & \cellcolor{scorebest!100.00!white}\textbf{5.60} & \cellcolor{scorebest!97.85!white}\underline{98.66} & \cellcolor{scorebest!13.19!white}15.91 & \cellcolor{scorebest!15.65!white}65.43 & \cellcolor{scorebest!5.86!white}12.52 & \cellcolor{scorebest!86.58!white}96.99 & \cellcolor{scorebest!46.72!white}11.47 & \cellcolor{scorebest!97.00!white}90.79  \\
UniDepthV2~\cite{piccinelli2026unidepthv2} & \cellcolor{scorebest!31.97!white}11.68 & \cellcolor{scorebest!51.91!white}87.44 & \cellcolor{scorebest!21.64!white}5.51 & \cellcolor{scorebest!82.55!white}99.40 & \cellcolor{scorebest!1.16!white}15.06 & \cellcolor{scorebest!8.14!white}82.64 & \cellcolor{scorebest!27.95!white}8.43 & \cellcolor{scorebest!95.74!white}96.21 & \cellcolor{scorebest!31.62!white}12.57 & \cellcolor{scorebest!71.53!white}84.61 & \cellcolor{scorebest!14.77!white}15.48 & \cellcolor{scorebest!32.51!white}73.28 & \cellcolor{scorebest!41.36!white}6.75 & \cellcolor{scorebest!99.11!white}99.48 & \cellcolor{scorebest!24.48!white}17.96 & \cellcolor{scorebest!90.50!white}76.48  \\
UniK3D~\cite{piccinelli2025unik3d} & \cellcolor{scorebest!34.75!white}11.28 & \cellcolor{scorebest!68.96!white}\underline{91.08} & \cellcolor{scorebest!0.03!white}14.40 & \cellcolor{scorebest!42.35!white}98.38 & \cellcolor{scorebest!0.00!white}17.67 & \cellcolor{scorebest!0.00!white}73.69 & \cellcolor{scorebest!14.54!white}10.73 & \cellcolor{scorebest!91.28!white}93.97 & \cellcolor{scorebest!35.37!white}11.77 & \cellcolor{scorebest!79.34!white}88.86 & \cellcolor{scorebest!47.77!white}10.86 & \cellcolor{scorebest!72.12!white}85.94 & \cellcolor{scorebest!100.00!white}\textbf{4.34} & \cellcolor{scorebest!100.00!white}\textbf{99.65} & \cellcolor{scorebest!61.79!white}\underline{9.15} & \cellcolor{scorebest!99.62!white}\underline{97.07}  \\
MoGe-2~\cite{wang2025moge2} & \cellcolor{scorebest!35.87!white}\underline{11.13} & \cellcolor{scorebest!45.14!white}85.82 & \cellcolor{scorebest!36.29!white}4.49 & \cellcolor{scorebest!90.49!white}99.56 & \cellcolor{scorebest!22.88!white}11.48 & \cellcolor{scorebest!46.59!white}90.46 & \cellcolor{scorebest!3.12!white}15.97 & \cellcolor{scorebest!49.84!white}71.85 & \cellcolor{scorebest!95.12!white}\underline{5.84} & \cellcolor{scorebest!100.00!white}\textbf{99.78} & \cellcolor{scorebest!13.19!white}15.91 & \cellcolor{scorebest!8.50!white}60.67 & \cellcolor{scorebest!14.24!white}9.93 & \cellcolor{scorebest!94.64!white}98.61 & \cellcolor{scorebest!34.63!white}14.29 & \cellcolor{scorebest!92.08!white}79.79  \\
\midrule
Ours & \cellcolor{scorebest!100.00!white}\textbf{6.60} & \cellcolor{scorebest!100.00!white}\textbf{96.67} & \cellcolor{scorebest!100.00!white}\textbf{2.67} & \cellcolor{scorebest!91.00!white}\underline{99.57} & \cellcolor{scorebest!84.61!white}\underline{9.07} & \cellcolor{scorebest!100.00!white}\textbf{96.00} & \cellcolor{scorebest!49.79!white}\underline{6.49} & \cellcolor{scorebest!97.09!white}\underline{96.88} & \cellcolor{scorebest!81.80!white}6.60 & \cellcolor{scorebest!90.54!white}94.83 & \cellcolor{scorebest!100.00!white}\textbf{8.00} & \cellcolor{scorebest!100.00!white}\textbf{92.97} & \cellcolor{scorebest!32.25!white}7.48 & \cellcolor{scorebest!93.73!white}98.43 & \cellcolor{scorebest!100.00!white}\textbf{5.88} & \cellcolor{scorebest!100.00!white}\textbf{98.02}  \\
\bottomrule
\end{tabular}}
\endgroup
\end{table*}

\begin{table*}[t]
\centering
\caption{\textbf{Per-dataset video agent comparison.} AbsRel and $\delta_1$ (\%) per dataset on the 20 clips accepted by the agent, with the number of accepted clips in parentheses. Overall is the unweighted mean over the five datasets, as in Tab.~3 of the main paper. We mark the \textbf{best} and \underline{second best} in each column, and darker green marks better scores within each column. $^\dagger$Without the default output mask. Scores on datasets with a single accepted clip are noisy.}
\label{tab:supp-agent-video-per-dataset}
\begingroup
\definecolor{scorebest}{rgb}{0.65,0.85,0.70}
\scriptsize
\setlength{\tabcolsep}{3pt}
\renewcommand{\arraystretch}{1.15}
\resizebox{\textwidth}{!}{%
\begin{tabular}{l*{12}{c}}
\toprule
\multirow{2}{*}{Method} & \multicolumn{2}{c}{Overall} & \multicolumn{2}{c}{Bonn (1)} & \multicolumn{2}{c}{TUM (1)} & \multicolumn{2}{c}{ScanNetv2 (5)} & \multicolumn{2}{c}{KITTI (11)} & \multicolumn{2}{c}{HAMMER (2)} \\
\cmidrule(lr){2-3} \cmidrule(lr){4-5} \cmidrule(lr){6-7} \cmidrule(lr){8-9} \cmidrule(lr){10-11} \cmidrule(lr){12-13}
 & AbsRel $\downarrow$ & $\delta_1\uparrow$ & AbsRel $\downarrow$ & $\delta_1\uparrow$ & AbsRel $\downarrow$ & $\delta_1\uparrow$ & AbsRel $\downarrow$ & $\delta_1\uparrow$ & AbsRel $\downarrow$ & $\delta_1\uparrow$ & AbsRel $\downarrow$ & $\delta_1\uparrow$ \\
\midrule
MapAnything$^\dagger$~\cite{keetha2026mapanything} & \cellcolor{scorebest!0.00!white}28.54 & \cellcolor{scorebest!0.14!white}60.17 & \cellcolor{scorebest!79.19!white}4.07 & \cellcolor{scorebest!100.00!white}\textbf{99.50} & \cellcolor{scorebest!56.20!white}12.45 & \cellcolor{scorebest!82.24!white}81.50 & \cellcolor{scorebest!0.00!white}50.88 & \cellcolor{scorebest!0.00!white}24.38 & \cellcolor{scorebest!49.10!white}\underline{8.84} & \cellcolor{scorebest!93.68!white}\underline{95.46} & \cellcolor{scorebest!0.00!white}66.45 & \cellcolor{scorebest!0.00!white}0.00  \\
ViPE~\cite{huang2025vipe} & \cellcolor{scorebest!0.00!white}28.25 & \cellcolor{scorebest!0.00!white}56.58 & \cellcolor{scorebest!28.08!white}6.34 & \cellcolor{scorebest!77.45!white}98.24 & \cellcolor{scorebest!0.00!white}71.83 & \cellcolor{scorebest!0.00!white}8.02 & \cellcolor{scorebest!11.51!white}15.00 & \cellcolor{scorebest!48.03!white}73.00 & \cellcolor{scorebest!2.54!white}22.27 & \cellcolor{scorebest!27.77!white}60.19 & \cellcolor{scorebest!3.31!white}25.80 & \cellcolor{scorebest!76.86!white}43.42  \\
Video Depth Anything~\cite{chen2025videodepthanything} & \cellcolor{scorebest!0.00!white}27.20 & \cellcolor{scorebest!0.05!white}59.14 & \cellcolor{scorebest!0.00!white}18.55 & \cellcolor{scorebest!0.00!white}85.12 & \cellcolor{scorebest!81.76!white}\underline{9.86} & \cellcolor{scorebest!98.62!white}\underline{94.19} & \cellcolor{scorebest!20.66!white}11.53 & \cellcolor{scorebest!83.29!white}91.04 & \cellcolor{scorebest!0.00!white}38.57 & \cellcolor{scorebest!0.01!white}25.30 & \cellcolor{scorebest!0.01!white}57.49 & \cellcolor{scorebest!0.93!white}0.04  \\
VeloDepth~\cite{piccinelli2026velodepth} & \cellcolor{scorebest!3.29!white}17.34 & \cellcolor{scorebest!2.50!white}66.48 & \cellcolor{scorebest!9.41!white}8.80 & \cellcolor{scorebest!50.80!white}96.41 & \cellcolor{scorebest!19.58!white}20.93 & \cellcolor{scorebest!31.65!white}43.31 & \cellcolor{scorebest!5.17!white}19.96 & \cellcolor{scorebest!34.08!white}64.84 & \cellcolor{scorebest!10.85!white}15.83 & \cellcolor{scorebest!59.37!white}78.53 & \cellcolor{scorebest!5.83!white}21.20 & \cellcolor{scorebest!80.15!white}49.32  \\
TTT3R~\cite{chen2026ttt3r} & \cellcolor{scorebest!3.33!white}17.31 & \cellcolor{scorebest!5.51!white}69.79 & \cellcolor{scorebest!16.85!white}7.50 & \cellcolor{scorebest!77.95!white}98.27 & \cellcolor{scorebest!11.44!white}25.62 & \cellcolor{scorebest!11.94!white}27.13 & \cellcolor{scorebest!80.51!white}4.92 & \cellcolor{scorebest!97.90!white}97.93 & \cellcolor{scorebest!20.87!white}12.74 & \cellcolor{scorebest!72.32!white}85.14 & \cellcolor{scorebest!0.93!white}35.75 & \cellcolor{scorebest!75.11!white}40.50  \\
CUT3R~\cite{wang2025cut3r} & \cellcolor{scorebest!3.74!white}16.97 & \cellcolor{scorebest!5.54!white}69.81 & \cellcolor{scorebest!20.91!white}7.01 & \cellcolor{scorebest!80.97!white}98.45 & \cellcolor{scorebest!11.18!white}25.82 & \cellcolor{scorebest!10.92!white}26.18 & \cellcolor{scorebest!100.00!white}\textbf{4.13} & \cellcolor{scorebest!99.52!white}\underline{98.68} & \cellcolor{scorebest!22.06!white}12.48 & \cellcolor{scorebest!72.68!white}85.32 & \cellcolor{scorebest!0.97!white}35.41 & \cellcolor{scorebest!75.07!white}40.44  \\
Mem3R~\cite{liu2026mem3r} & \cellcolor{scorebest!4.85!white}16.19 & \cellcolor{scorebest!9.18!white}72.56 & \cellcolor{scorebest!23.03!white}6.79 & \cellcolor{scorebest!79.95!white}98.39 & \cellcolor{scorebest!12.32!white}24.97 & \cellcolor{scorebest!17.87!white}32.33 & \cellcolor{scorebest!98.01!white}\underline{4.20} & \cellcolor{scorebest!99.31!white}98.58 & \cellcolor{scorebest!15.13!white}14.26 & \cellcolor{scorebest!69.22!white}83.59 & \cellcolor{scorebest!1.79!white}30.74 & \cellcolor{scorebest!80.46!white}49.92  \\
Depth Anything 3~\cite{lin2026depthanything3} & \cellcolor{scorebest!21.48!white}\underline{11.25} & \cellcolor{scorebest!10.19!white}\underline{73.20} & \cellcolor{scorebest!89.53!white}\underline{3.82} & \cellcolor{scorebest!98.65!white}\underline{99.43} & \cellcolor{scorebest!22.05!white}19.91 & \cellcolor{scorebest!32.57!white}44.02 & \cellcolor{scorebest!81.15!white}4.89 & \cellcolor{scorebest!100.00!white}\textbf{98.90} & \cellcolor{scorebest!1.58!white}24.15 & \cellcolor{scorebest!0.00!white}23.92 & \cellcolor{scorebest!100.00!white}\textbf{3.49} & \cellcolor{scorebest!100.00!white}\textbf{99.72}  \\
\midrule
Ours & \cellcolor{scorebest!100.00!white}\textbf{6.03} & \cellcolor{scorebest!100.00!white}\textbf{98.20} & \cellcolor{scorebest!100.00!white}\textbf{3.60} & \cellcolor{scorebest!94.31!white}99.20 & \cellcolor{scorebest!100.00!white}\textbf{8.59} & \cellcolor{scorebest!100.00!white}\textbf{95.27} & \cellcolor{scorebest!74.55!white}5.22 & \cellcolor{scorebest!99.20!white}98.53 & \cellcolor{scorebest!100.00!white}\textbf{5.96} & \cellcolor{scorebest!100.00!white}\textbf{98.41} & \cellcolor{scorebest!46.57!white}\underline{6.77} & \cellcolor{scorebest!99.96!white}\underline{99.58}  \\
\bottomrule
\end{tabular}}
\endgroup
\end{table*}

\begin{table}[t]
\centering
\caption{\textbf{Accepted cases per dataset} of the agent.}
\label{tab:acceptance-counts}
\small
\setlength{\tabcolsep}{5pt}
\renewcommand{\arraystretch}{1.1}
\scalebox{0.9}{%
\begin{tabular}{lrrrr}
\toprule
& \multicolumn{2}{c}{Images} & \multicolumn{2}{c}{Videos} \\
\cmidrule(lr){2-3}\cmidrule(lr){4-5}
Dataset & Accepted & Rate & Accepted & Rate \\
\midrule
Bonn      & 1/702   & 0.1\%  & 1/26  & 3.8\%  \\
TUM       & - & - & 1/31  & 3.2\%  \\
ScanNetv2 & - & - & 5/30  & 16.7\% \\
NYUv2     & 21/654  & 3.2\%  & - & - \\
KITTI     & 111/652 & 17.0\% & 11/13 & 84.6\% \\
ETH3D     & 39/454  & 8.6\%  & - & - \\
DIODE     & 44/771  & 5.7\%  & - & - \\
iBims-1   & 5/100   & 5.0\%  & - & - \\
HAMMER    & 70/775  & 9.0\%  & 2/11  & 18.2\% \\
\midrule
All       & 291/4,108 & 7.1\% & 20/111 & 18.0\% \\
\bottomrule
\end{tabular}}
\end{table}

\cref{tab:supp-agent-mono-per-dataset,tab:supp-agent-video-per-dataset} provide a per-dataset breakdown of~Tabs.~2 and~3 of the main paper.
The agent has the best overall AbsRel in both settings.
On accepted cases, it has the best AbsRel on three of the seven monocular datasets (Bonn, DIODE, and HAMMER).
\cref{tab:acceptance-counts} lists the number of accepted cases per dataset.

\subsection{Additional depth and dimension labels}
\label{app:interactive-qualitative}
\begin{figure*}[t]
  \centering
  \includegraphics[width=\linewidth]{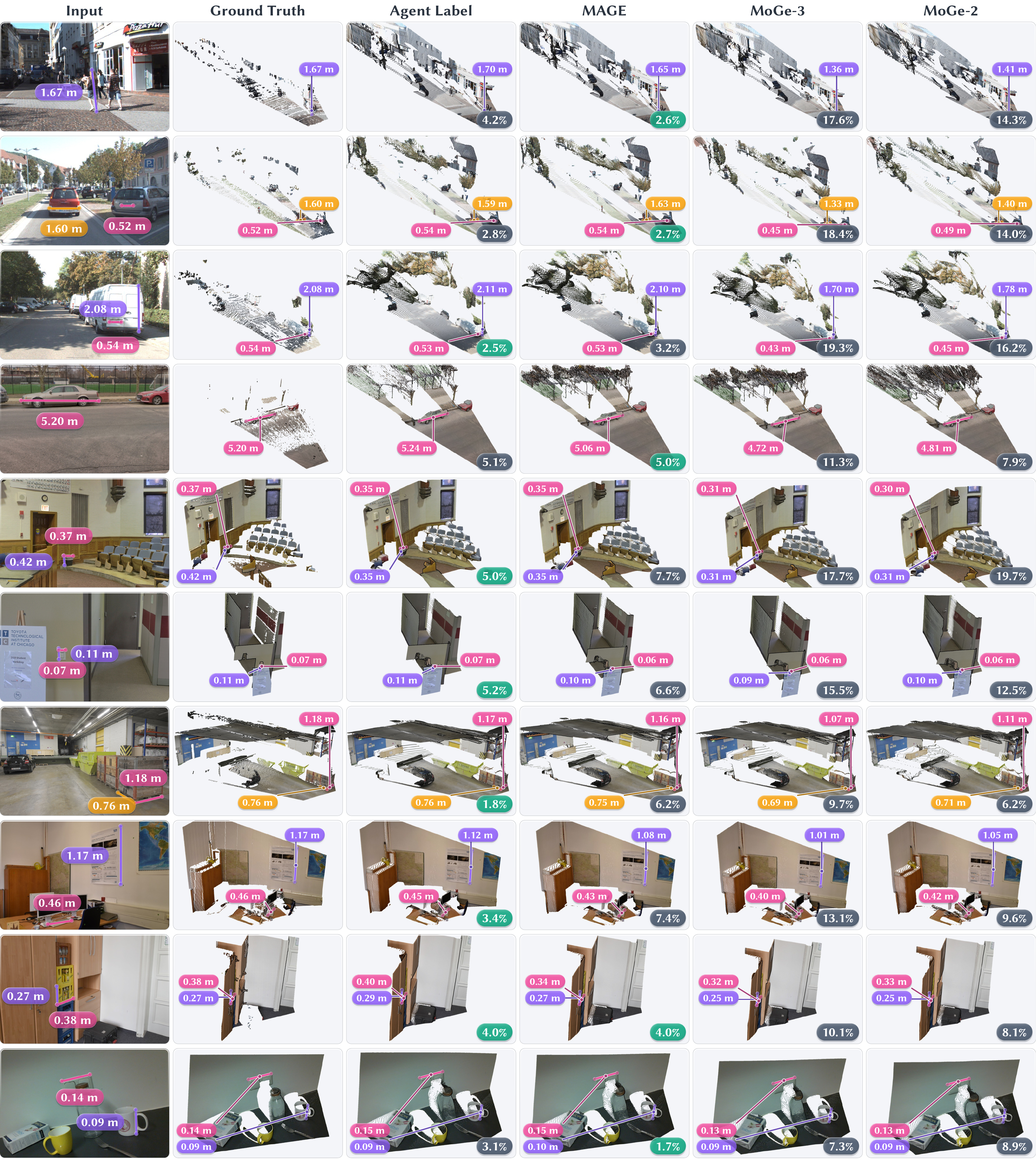}
  \caption{\textbf{Additional metric depth results.}
  We show selected images accepted by the agent from KITTI, DIODE, ETH3D, iBims-1, and HAMMER, cropped to a common aspect ratio.
Each point cloud lifts its depth map with the ground truth intrinsics.
The pills give object dimensions in meters, measured in the depth of each column.
The pill at the bottom right gives the AbsRel on the full image, and green marks the lowest value in each row.}
  \label{fig:supp-qualitative-depth}
\end{figure*}

\cref{fig:supp-qualitative-depth} compares the metric depth of the agent and \modelname{} with ground truth, MoGe-3, and MoGe-2, which are the baselines with the lowest mean AbsRel in Tab.~1 of the main paper.
The images are accepted by the agent and come from five datasets, covering street, parking, hall, office, and tabletop scenes with depths from about 0.5\,m to 40\,m.
As shown in the figure, our agentic pipeline and \modelname{} can reliably predict accurate metric scale while preserving the relative depth of MoGe-3.

\subsection{Agent labeling examples}
\begin{figure*}[t]
  \centering
  \includegraphics[width=\linewidth]{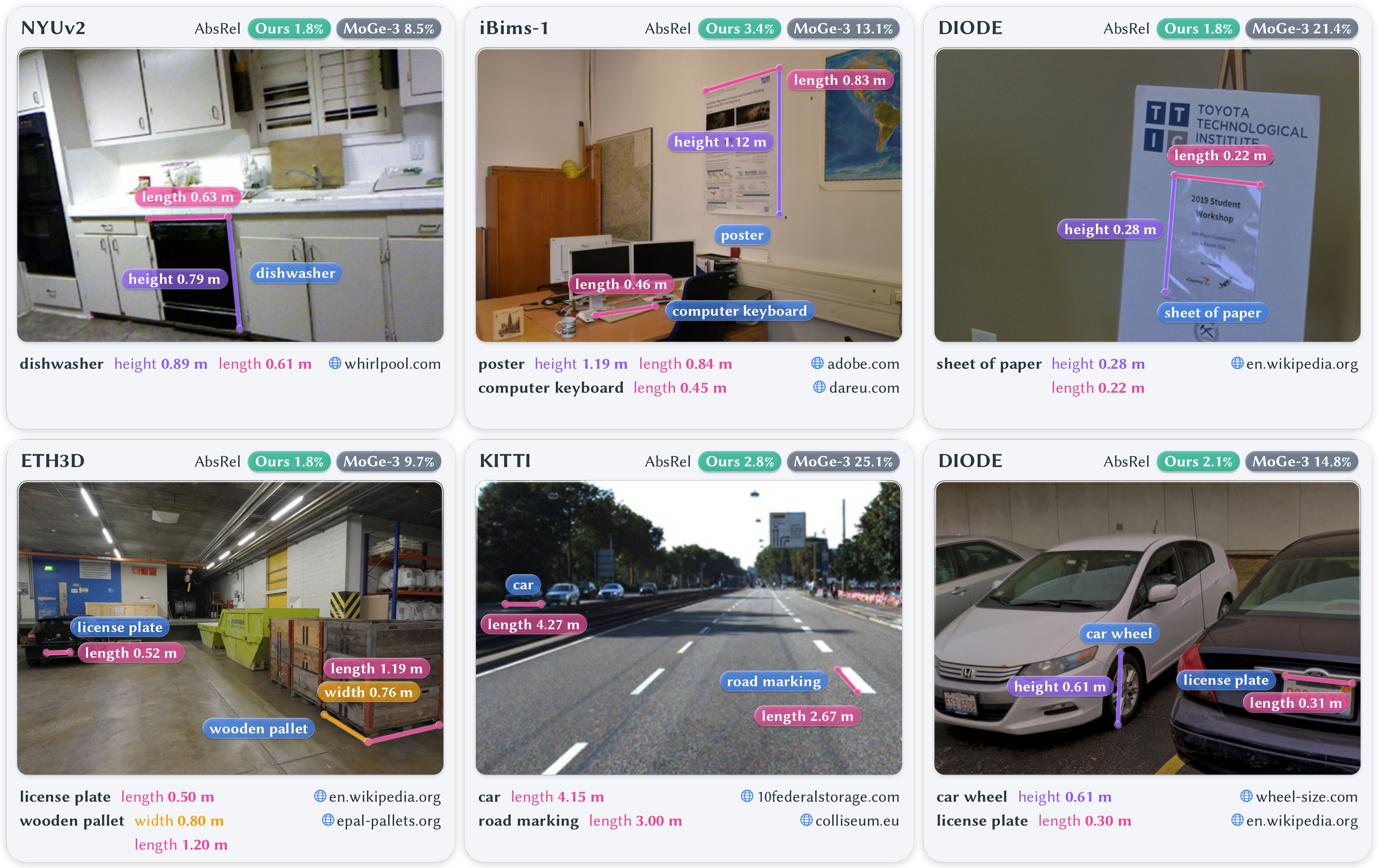}
  \caption{\textbf{Examples of agent labeling.}
  Each card shows an evaluation image accepted by the agent, with some of the accidental rulers that support its final scale.
  Pills on the image give the dimension of each ruler and its metric length implied by the final scale, and the rows below give the size retrieved for the same object and dimension and its source.
  The pills at the top compare the AbsRel of the agent with that of MoGe-3 on the image.}
  \label{fig:agent-labeling-examples}
\end{figure*}

\paragraph{Qualitative results.}
\cref{fig:agent-labeling-examples} shows more qualitative results of the agent on accepted evaluation images from five datasets.
Each example marks the accidental rulers that support the final scale, together with the metric length implied by this scale.
Below each image, we list the size the agent retrieved for each ruler and its source, such as a manufacturer page or a standard.
The rulers range from small objects, such as a keyboard or a license plate, to large ones, such as a dishwasher, a pallet, or a car.

\subsection{Agent trajectories}
\label{app:agent-traces}
\begin{figure*}[t]
  \centering
  \includegraphics[width=\linewidth]{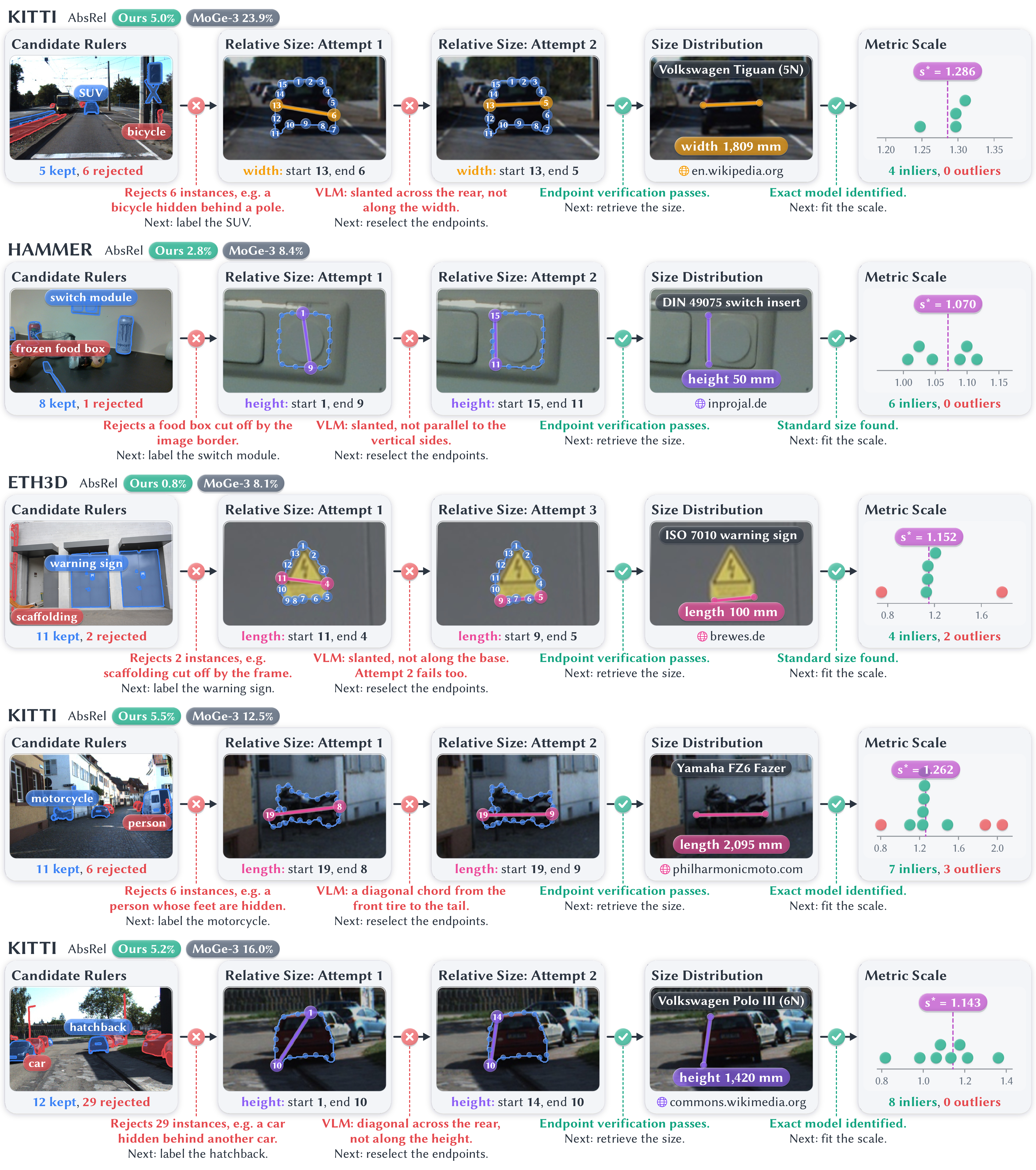}
  \caption{\textbf{Agent trajectories} on five images, following the recorded outputs of the agent.
  Each box is one output of the agent, and between the boxes we show the check that follows it, with its recorded reason shortened and the next move of the agent.
  Blue masks mark candidates that the VLM keeps, and red masks mark candidates that it rejects.
  In each case, endpoint verification rejects the first endpoint pair, and the agent reselects until a pair passes.
  The agent then identifies the exact model or a standard size, and estimates the scale $s^*$ from all measurements, with RANSAC removing outliers when there are enough measurements.}
  \label{fig:supp-agent-trace}
\end{figure*}

\cref{fig:supp-agent-trace} shows trajectories of the agent, following its recorded decisions from candidate identification through endpoint verification and size retrieval to scale estimation.
Each stage records the decision of the agent together with its reason, such as why an object is rejected or why an endpoint pair fails verification.
In these trajectories, later checks correct errors from earlier stages.

\subsection{Failure case}
\label{app:failure-case}
\begin{figure}[t]
  \centering
  \includegraphics[width=\linewidth]{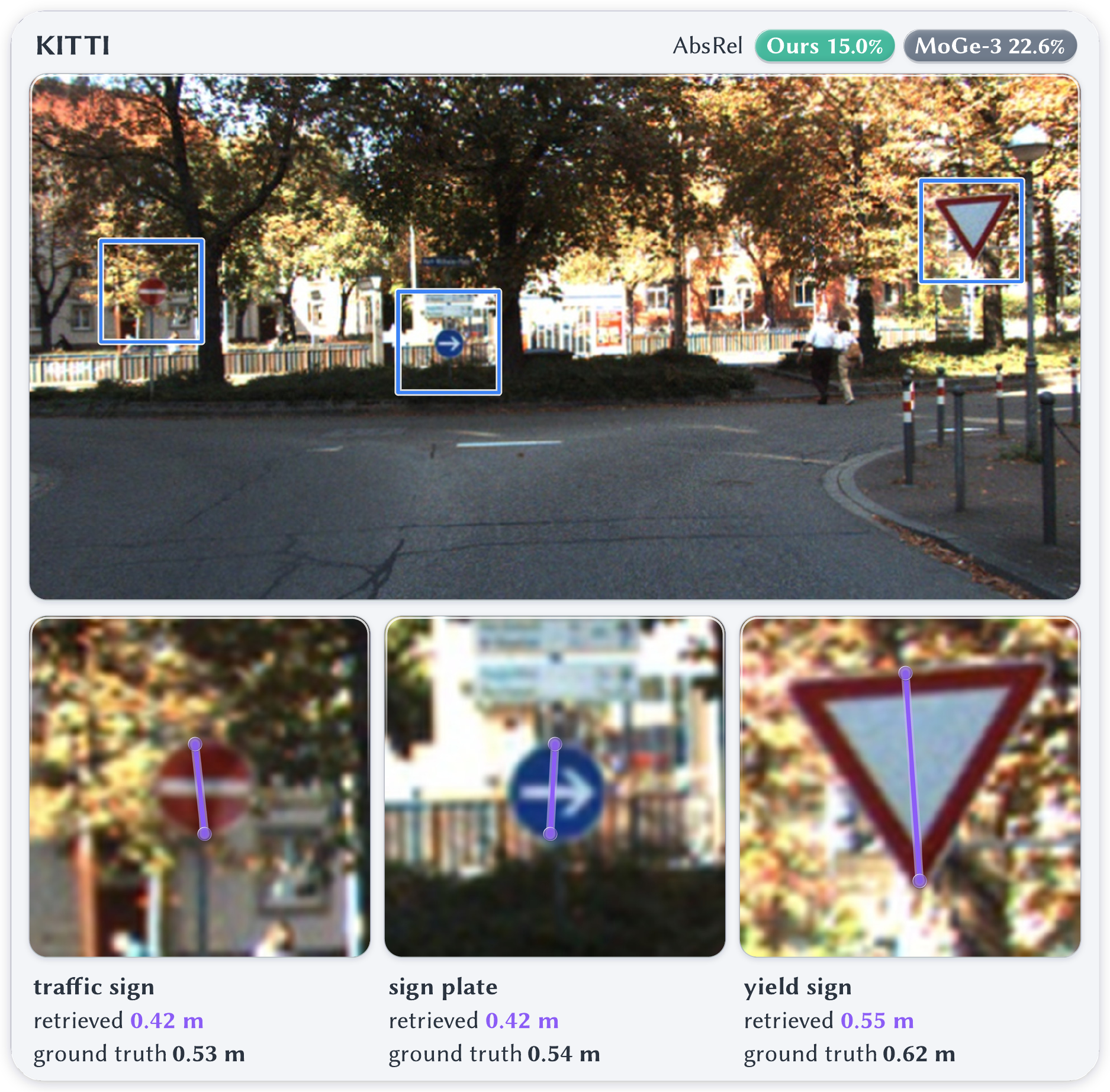}
  \caption{\textbf{Failure case of the agent.}
  The agent accepts this KITTI image and uses three traffic signs as accidental rulers, marked by the boxes.
  Each inset shows the height ruler of one sign, the height that the agent retrieves, and the ground truth height, measured in the depth after aligning its scale to the ground truth.
  The agent retrieves the smallest standard size of each sign, but the signs in this image are larger.}
  \label{fig:supp-failure-case}
\end{figure}

\cref{fig:supp-failure-case} shows a failure case of the agent on an accepted KITTI image.
The agent measures the relative sizes of the three traffic signs accurately, but it retrieves the smallest standard size of each sign, while the signs in this image are larger.
Since all rulers underestimate their sizes by a similar amount, they agree with each other, and RANSAC keeps all of them.
The final scale is therefore $14\%$ too small, which gives an AbsRel of $15.0\%$.

\subsection{Agent component ablations}
\label{app:agent-ablations}
\begin{table}[t]
\centering
\caption{\textbf{Agent component ablations.}
Monocular results on all 4,108 evaluation images.
Accepted is the number of images that each configuration accepts, and acceptance rate is their percentage.
AbsRel and $\delta_1$ (\%) are averaged over the 139 images that all five configurations accept.
We mark the \textbf{best} and \underline{second best} in each column.}
\label{tab:supp-agent-component-ablations}
\begingroup
\small
\setlength{\tabcolsep}{3pt}
\renewcommand{\arraystretch}{1.15}
\resizebox{\columnwidth}{!}{%
\begin{tabular}{lcccc}
\toprule
& & & \multicolumn{2}{c}{Common accepted (139)} \\
\cmidrule(lr){4-5}
Configuration & Accepted & Acceptance rate & AbsRel $\downarrow$ & $\delta_1$ $\uparrow$ \\
\midrule
Direct endpoint coordinates & 287 & 7.0\% & \underline{6.78} & 96.13 \\
Without endpoint verification & 854 & 20.8\% & 7.16 & \textbf{96.79} \\
Average of scale proposals & 291 & 7.1\% & 6.96 & 96.19 \\
Without RANSAC & 318 & 7.7\% & 7.01 & \textbf{96.79} \\
\midrule
Full pipeline & 291 & 7.1\% & \textbf{6.73} & \underline{96.20} \\
\bottomrule
\end{tabular}}
\endgroup
\end{table}

\cref{tab:supp-agent-component-ablations} ablates the components of the agent on the monocular evaluation set.
We compare the full pipeline with four variants: direct endpoint coordinates instead of candidate keypoints, no endpoint verification, a plain average of the scale proposals instead of the MAP estimator, and no RANSAC.
Since each variant accepts a different set of images, we compare their accuracy on the images that all five configurations accept.
On these images, removing any component raises the AbsRel, and the full pipeline has the lowest AbsRel.

\subsection{\modelname{} ablations}
\label{app:model-ablations}
\begin{table}[t]
\centering
\caption{\textbf{\modelname{} ablations.}
We compare LoRA with full fine-tuning of the scale backbone, and training on MoGe-3 data with training on RulerDepth-100K.
MoGe-3 real metric full uses all 5.02M real-world training frames of MoGe-3 with metric depth, and MoGe-3 real metric 100K samples 100K of these frames.
AbsRel and $\delta_1$ (\%) are unweighted means over the seven evaluation datasets of Tab.~1 of the main paper.
We mark the \textbf{best} and \underline{second best} in each column.}
\label{tab:supp-mage-ablations}
\begingroup
\footnotesize
\setlength{\tabcolsep}{4pt}
\renewcommand{\arraystretch}{1.1}
\begin{tabular}{llcc}
\toprule
Configuration & Training data & AbsRel $\downarrow$ & $\delta_1$ $\uparrow$ \\
\midrule
MoGe-3~\cite{kong2026moge3} & - & 14.70 & 77.18 \\
\midrule
Full fine-tuning & MoGe-3 real metric 100K & 12.64 & 84.50 \\
Full fine-tuning & MoGe-3 real metric full & 12.62 & 84.73 \\
\midrule
LoRA & RulerDepth-100K & \textbf{10.84} & \textbf{88.41} \\
Full fine-tuning & RulerDepth-100K & \underline{10.88} & \underline{88.40} \\
\bottomrule
\end{tabular}
\endgroup
\end{table}

\cref{tab:supp-mage-ablations} ablates the adaptation strategy and the training data of \modelname{}.
We compare \modelname{} with three variants: LoRA~\cite{hu2022lora} with rank 96 instead of full fine-tuning of the scale backbone, and full fine-tuning on MoGe-3 real metric 100K or MoGe-3 real metric full instead of RulerDepth-100K.
Both variants trained on MoGe-3 data are worse than \modelname{}, even with MoGe-3 real metric full, which has 50 times more frames than RulerDepth-100K.
Our agent can label in-the-wild Internet videos, which may cover a broader distribution of scenes than the real-world metric data of MoGe-3.
This data is also fixed, while our agent can label more videos to keep scaling the training data.
LoRA performs on par with full fine-tuning while training only 38 million parameters (about $6\%$ of the total parameter count), so \modelname{} does not require full fine-tuning to benefit from our labels.

\subsection{Training data scale}
\label{app:data-scaling}
\begin{figure}[t]
  \centering
  \includegraphics[width=\linewidth]{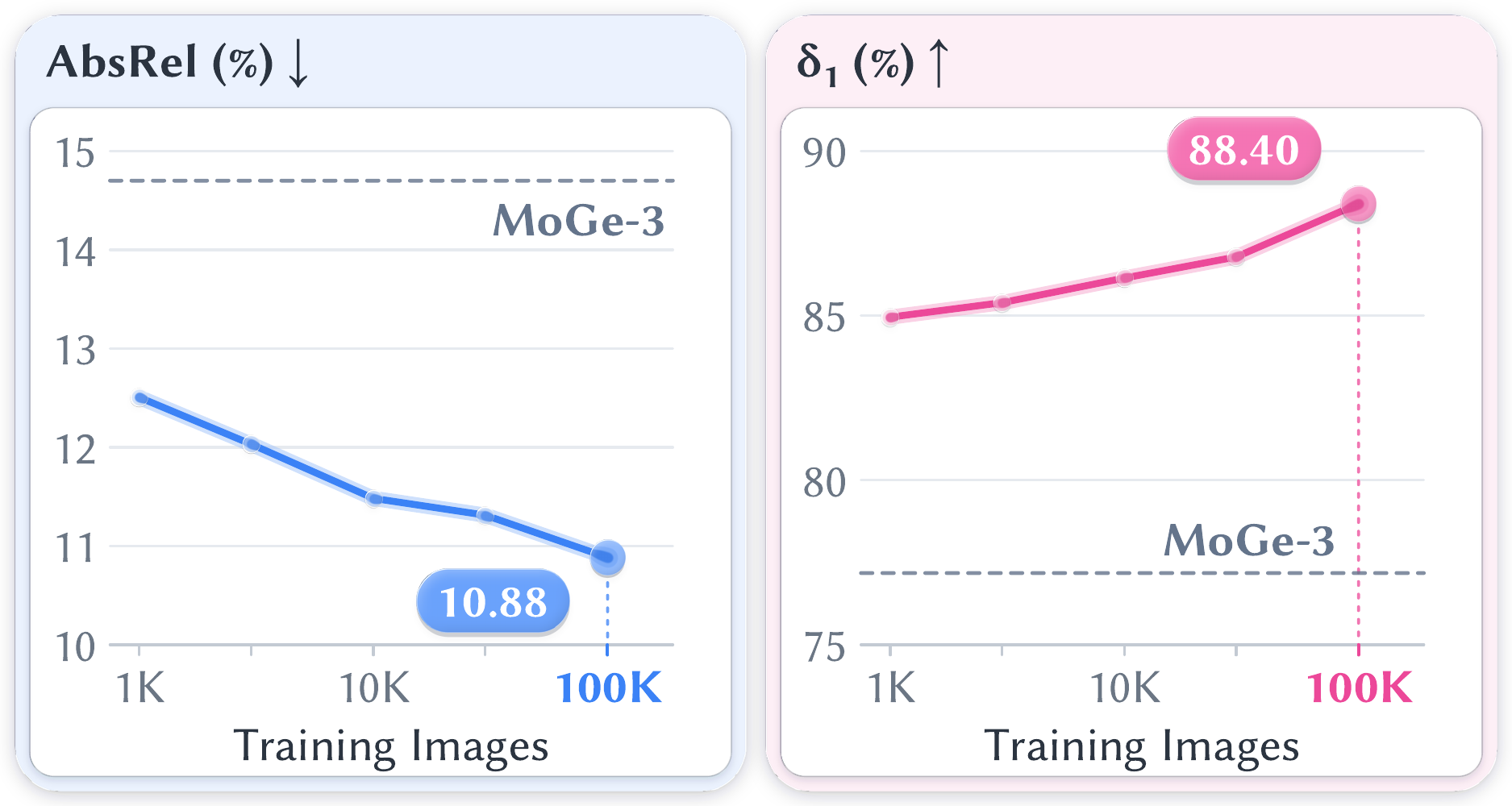}
  \caption{\textbf{Dataset size scaling behavior.}
  We train \modelname{} on increasing amounts of data from RulerDepth-100K.
  We report average metrics across seven datasets (dashed line shows MoGe-3).
  Our model improves with more training data, suggesting that further increasing dataset size beyond 100K can improve its accuracy.
  }
  \label{fig:amortized-scaling}
\end{figure}

\begin{table}[t]
\centering
\caption{\textbf{Agentic pipeline with different base models.}
Monocular results on all 4,108 evaluation images.
Accepted is the number of images that each configuration accepts, and acceptance rate is their percentage.
AbsRel and $\delta_1$ (\%) are unweighted means over the five datasets that contain the 40 images that both configurations accept.
Bold marks the better configuration in each column.}
\label{tab:supp-agent-base-model-ablation}
\begingroup
\small
\setlength{\tabcolsep}{3pt}
\renewcommand{\arraystretch}{1.15}
\resizebox{\columnwidth}{!}{%
\begin{tabular}{lcccc}
\toprule
& & & \multicolumn{2}{c}{Common accepted (40)} \\
\cmidrule(lr){4-5}
Configuration & Accepted & Acceptance rate & AbsRel $\downarrow$ & $\delta_1$ $\uparrow$ \\
\midrule
Ours + GPT-6 Astra & 67 & 1.6\% & \textbf{5.12} & \textbf{98.34} \\
\midrule
Ours + Gemini 3.5 Flash & 291 & 7.1\% & 6.14 & 98.19 \\
\bottomrule
\end{tabular}}
\endgroup
\end{table}

\paragraph{Dataset size scaling behavior.}
We next demonstrate that if we fix the quality of the data to be the same as that of RulerDepth-100K, our model keeps improving with more data. We do this by training \modelname{} on between 1K and 100K images chosen randomly from RulerDepth-100K.
\cref{fig:amortized-scaling} shows the average metrics across all evaluation datasets as the amount of training data increases.
This result suggests that labeling and curating even more than 2.3 million videos using our pipeline can further improve metric prediction.

\subsection{Agentic pipeline with different base models}
\cref{tab:supp-agent-base-model-ablation} runs our pipeline with two base models, Gemini 3.5 Flash and GPT-6 Astra~\cite{openai2026gpt6astra}, on the monocular evaluation set.
Apart from the base model, both use the configuration described in \cref{app:agent-eval}.
Since the two configurations accept different images, we compare their accuracy on the 40 images that both accept.
On these images, GPT-6 Astra lowers the AbsRel from $6.14\%$ to $5.12\%$ and raises $\delta_1$ from $98.19\%$ to $98.34\%$.
This shows that our pipeline is compatible with different base models and becomes more accurate with a more advanced one.
However, GPT-6 Astra is also more selective and accepts 67 images, while Gemini 3.5 Flash accepts 291.

\subsection{General harness with different base models}
\label{app:harness-ablation}
\begin{table}[t]
\centering
\caption{\textbf{General harness with different base models.}
All rows use the 291 monocular images accepted by our pipeline, which are the accepted cases of Tab.~2 in the main paper.
The general harness reports at least one measured object on each of these images with every base model, so no row uses the fallback.
AbsRel and $\delta_1$ are in percent and are unweighted means over the seven datasets.
The general harness denotes Codex, and our pipeline uses Gemini 3.5 Flash.
We mark the \textbf{best} and \underline{second best} in each column.}
\label{tab:supp-agent-harness-ablation}
\begingroup
\small
\setlength{\tabcolsep}{3pt}
\renewcommand{\arraystretch}{1.15}
\begin{tabular}{lcc}
\toprule
Method & AbsRel $\downarrow$ & $\delta_1$ $\uparrow$ \\
\midrule
General harness + Gemini 3.5 Flash & 12.53 & 81.08  \\
General harness + GPT-6 Luna & 11.17 & 82.62  \\
General harness + GPT-6 Astra & \underline{6.78} & \underline{93.46}  \\
\midrule
Ours + Gemini 3.5 Flash & \textbf{6.60} & \textbf{96.67}  \\
\bottomrule
\end{tabular}
\endgroup
\end{table}

\begin{figure*}[t]
  \centering
  \includegraphics[width=\linewidth]{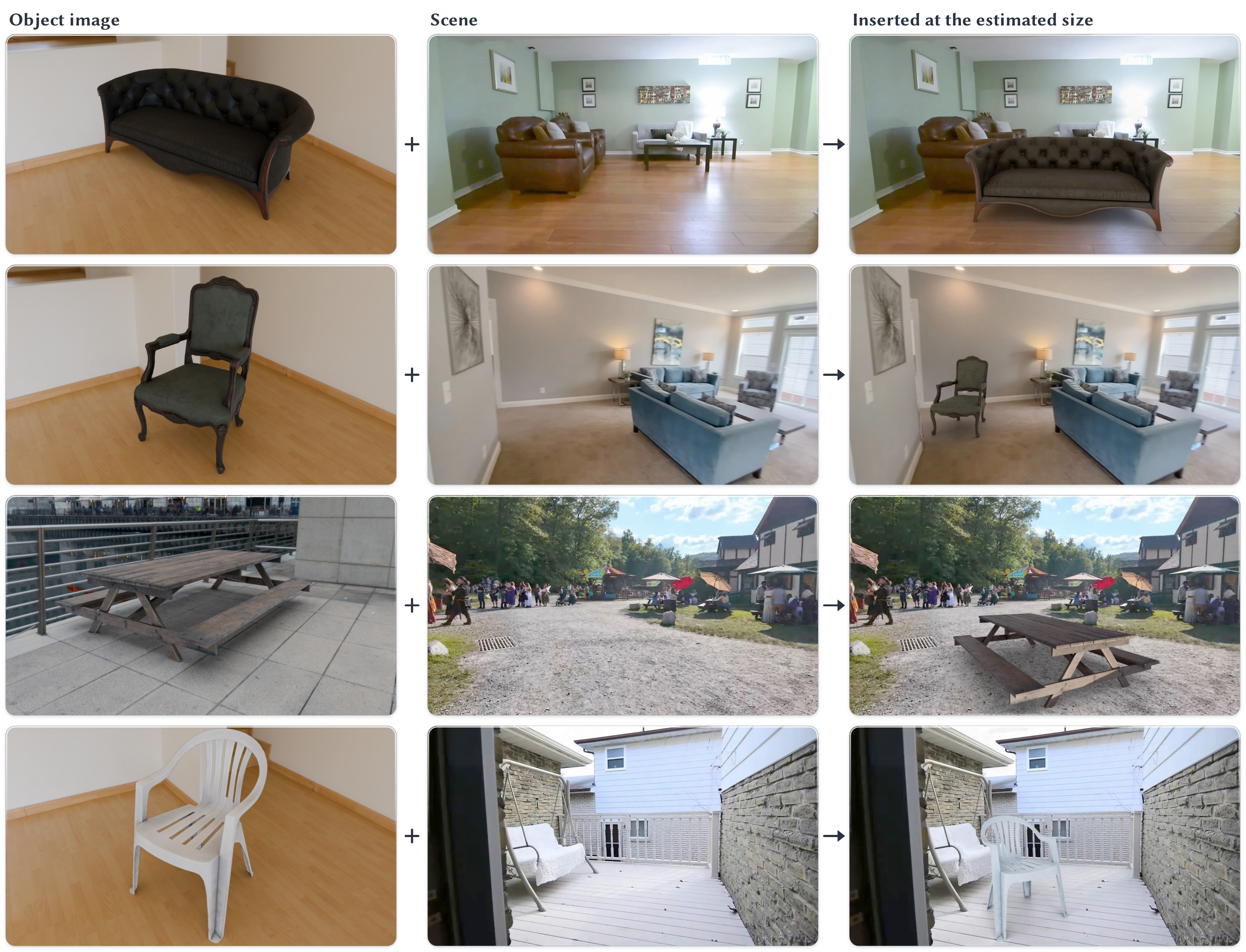}
  \caption{\textbf{Object insertion.}
  Each object image is a rendering of a 3D model, and \modelname{} reconstructs the object from this image.
  We scale the model to the size that \modelname{} estimates and insert it into a scene.
  The object stands on the fitted floor plane, and the scene geometry receives its shadow.}
  \label{fig:supp-object-insertion}
\end{figure*}
\cref{tab:supp-agent-harness-ablation} replaces the base model of the general harness in Tab.~2 of the main paper with GPT-6 Luna~\cite{openai2026gpt6luna} and GPT-6 Astra, on the 291 images that our pipeline accepts.
All runs use high reasoning effort, and the GPT-6 models use OpenAI web search instead of Google Search.
A stronger base model improves the general harness, but it stays less accurate than our pipeline even with GPT-6 Astra.
Our pipeline outperforms it with Gemini 3.5 Flash, an older and much less capable model.
With the same base model, our pipeline is more accurate than the general harness.

\begin{table}[t]
\centering
\caption{\textbf{Our pipeline and the general harness with the same base models.}
All rows use the 40 monocular images that our pipeline accepts with both Gemini 3.5 Flash and GPT-6 Astra.
The general harness reports at least one measured object on each of these images with both base models, so no row uses the fallback.
AbsRel and $\delta_1$ are in percent and are unweighted means over the five datasets that contain these images.
We mark the \textbf{best} and \underline{second best} in each column.}
\label{tab:supp-agent-shared-base-model}
\begingroup
\small
\setlength{\tabcolsep}{3pt}
\renewcommand{\arraystretch}{1.15}
\begin{tabular}{lcc}
\toprule
Method & AbsRel $\downarrow$ & $\delta_1$ $\uparrow$ \\
\midrule
General harness + Gemini 3.5 Flash & 16.05 & 77.85  \\
General harness + GPT-6 Astra & \underline{5.89} & 97.60  \\
Ours + Gemini 3.5 Flash & 6.14 & \underline{98.19}  \\
Ours + GPT-6 Astra & \textbf{5.12} & \textbf{98.34}  \\
\bottomrule
\end{tabular}
\endgroup
\end{table}

\cref{tab:supp-agent-shared-base-model} compares our pipeline and the general harness with both base models on the 40 images that our pipeline accepts with both Gemini 3.5 Flash and GPT-6 Astra.
For each base model, our pipeline is more accurate than the general harness in both metrics.
A stronger base model also improves both, and our pipeline with GPT-6 Astra is the most accurate configuration.
On these 40 images, our pipeline with Gemini 3.5 Flash and the general harness with GPT-6 Astra are close, with a lower AbsRel for the general harness and a higher $\delta_1$ for our pipeline.
On the 291 images of \cref{tab:supp-agent-harness-ablation}, our pipeline with Gemini 3.5 Flash is more accurate in both metrics.

\let\SuppFloatBarrier\FloatBarrier\let\FloatBarrier\relax
\makeatletter
\let\arxiv@includegraphics\includegraphics
\def\arxiv@objcomp{appendix/figures/object_composition_11_23.pdf}
\def\arxiv@scenecomp{appendix/figures/scene_composition_img.pdf}
\renewcommand{\includegraphics}[2][]{\def\arxiv@file{#2}%
  \ifx\arxiv@file\arxiv@objcomp\arxiv@includegraphics[width=\linewidth]{#2}%
  \else\ifx\arxiv@file\arxiv@scenecomp\arxiv@includegraphics[width=\linewidth]{#2}%
  \else\arxiv@includegraphics[#1]{#2}\fi\fi}
\let\arxiv@xdblfloat\@xdblfloat
\def\@xdblfloat#1[#2]{\arxiv@xdblfloat{#1}[tp]}
\renewcommand{\dblfloatpagefraction}{0.9}
\makeatother
\section{Applications}
\label{app:applications}
\begin{figure*}[t]
  \centering
  \includegraphics[width=0.82\linewidth]{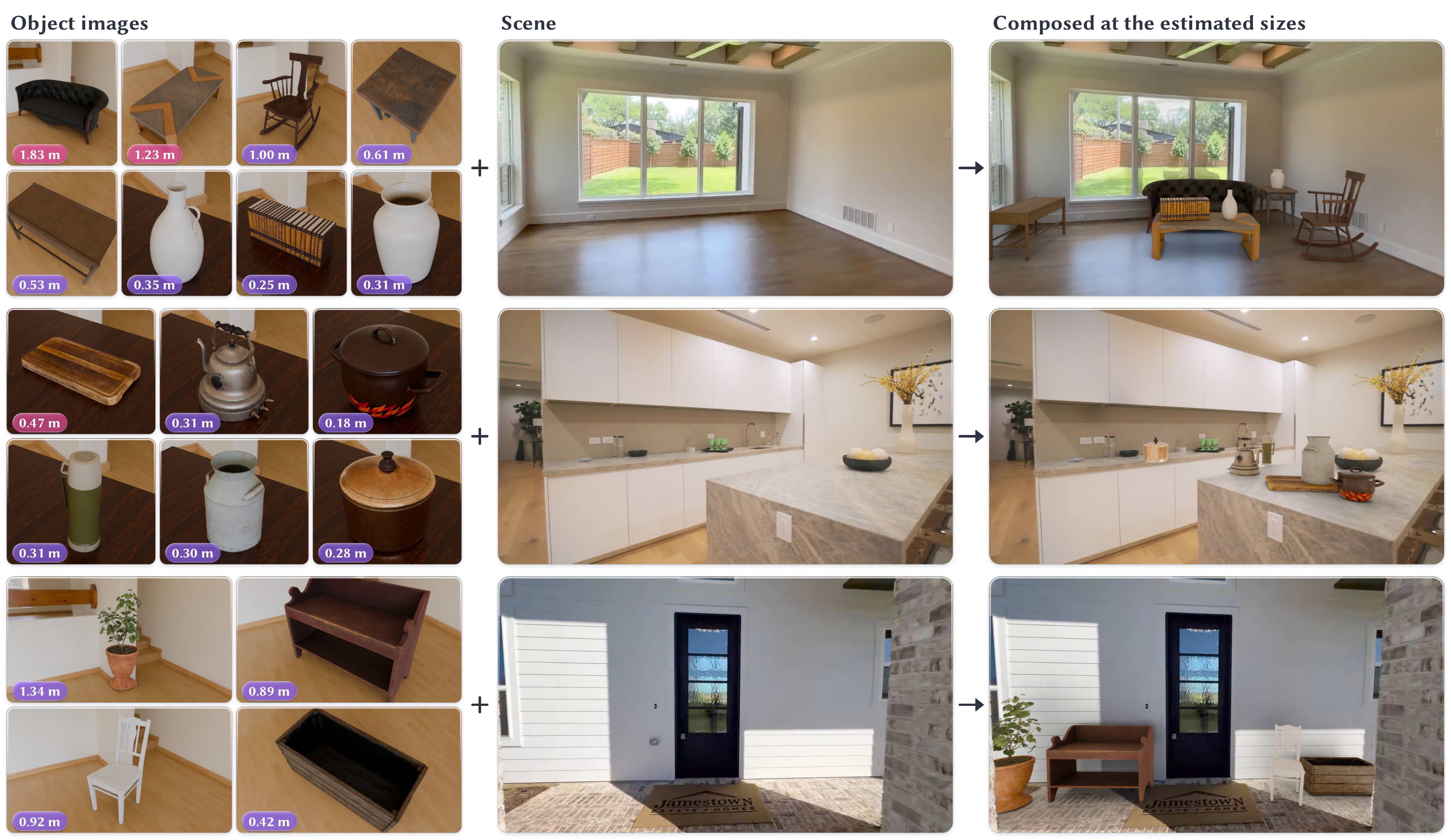}
  \caption{\textbf{Composing 3D objects in one scene.}
  Each object image is a rendering of a 3D model, and \modelname{} reconstructs each object from its own image.
  We scale every model to the size that \modelname{} estimates and place all of them in one scene.
  Large objects stand on the fitted floor plane, small objects stand on the furniture or countertop, and the scene geometry receives their shadows.
  The colored pills give the height (purple) or length (pink) estimated by \modelname{}.}
  \label{fig:supp-object-composition}
\end{figure*}

\begin{figure*}[t]
  \centering
  \includegraphics[width=0.78\linewidth]{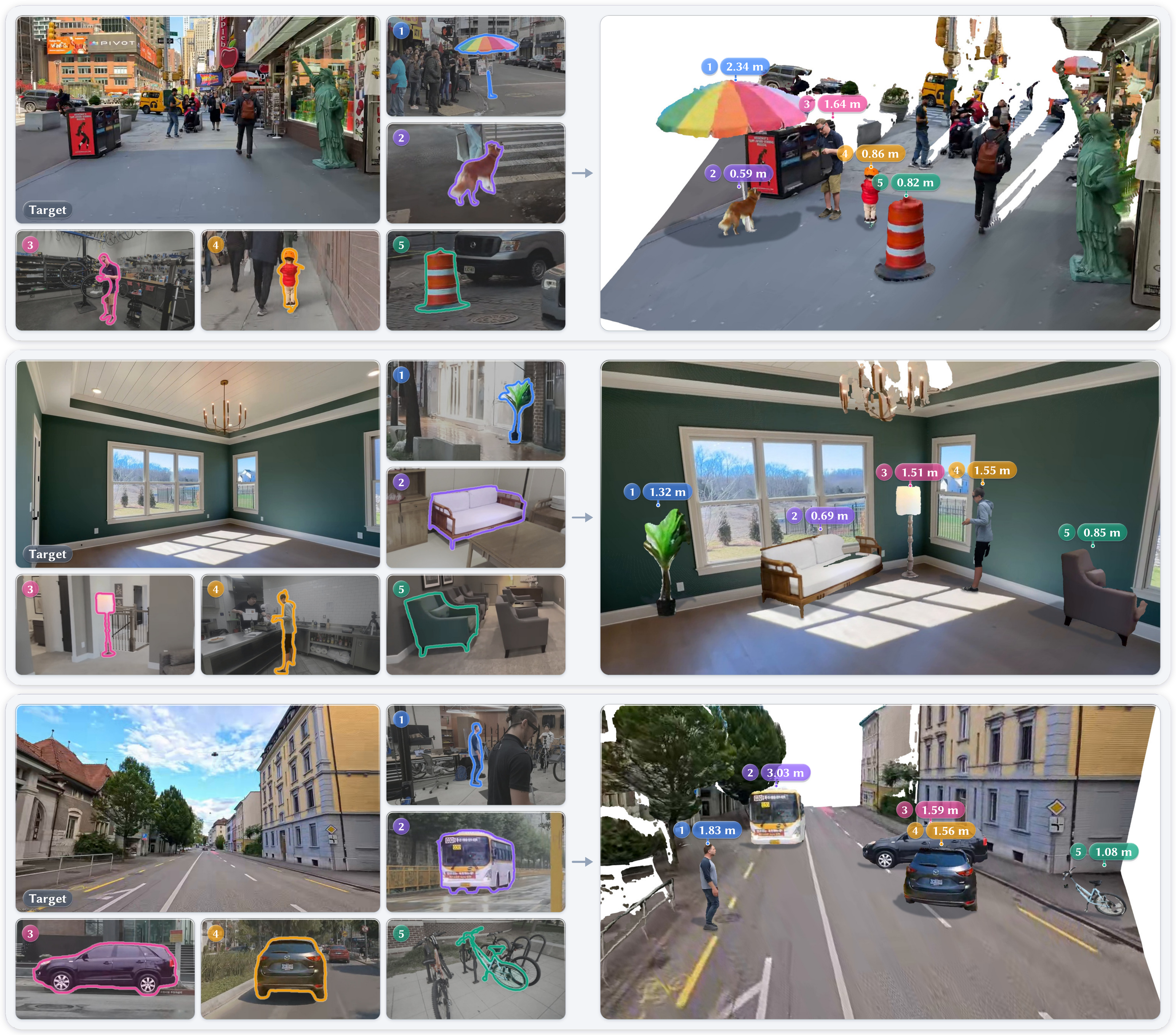}
  \caption{\textbf{Composing different scenes.}
  Each row places five objects from five other images into one target scene.
  The outlines mark the SAM 3 mask of each object in its source image, and the numbers match the objects in the composed scene.
  We do not rescale any object.
  Each object keeps its height above the fitted floor plane of its own image, stands on the fitted floor plane of the target scene, and is rotated about the vertical axis so that its observed side faces the camera.
  The pills give the height of each object, measured in its own metric points.}
  \label{fig:supp-scene-composition}
\end{figure*}

\begin{figure*}[t]
  \centering
  \includegraphics[width=\linewidth]{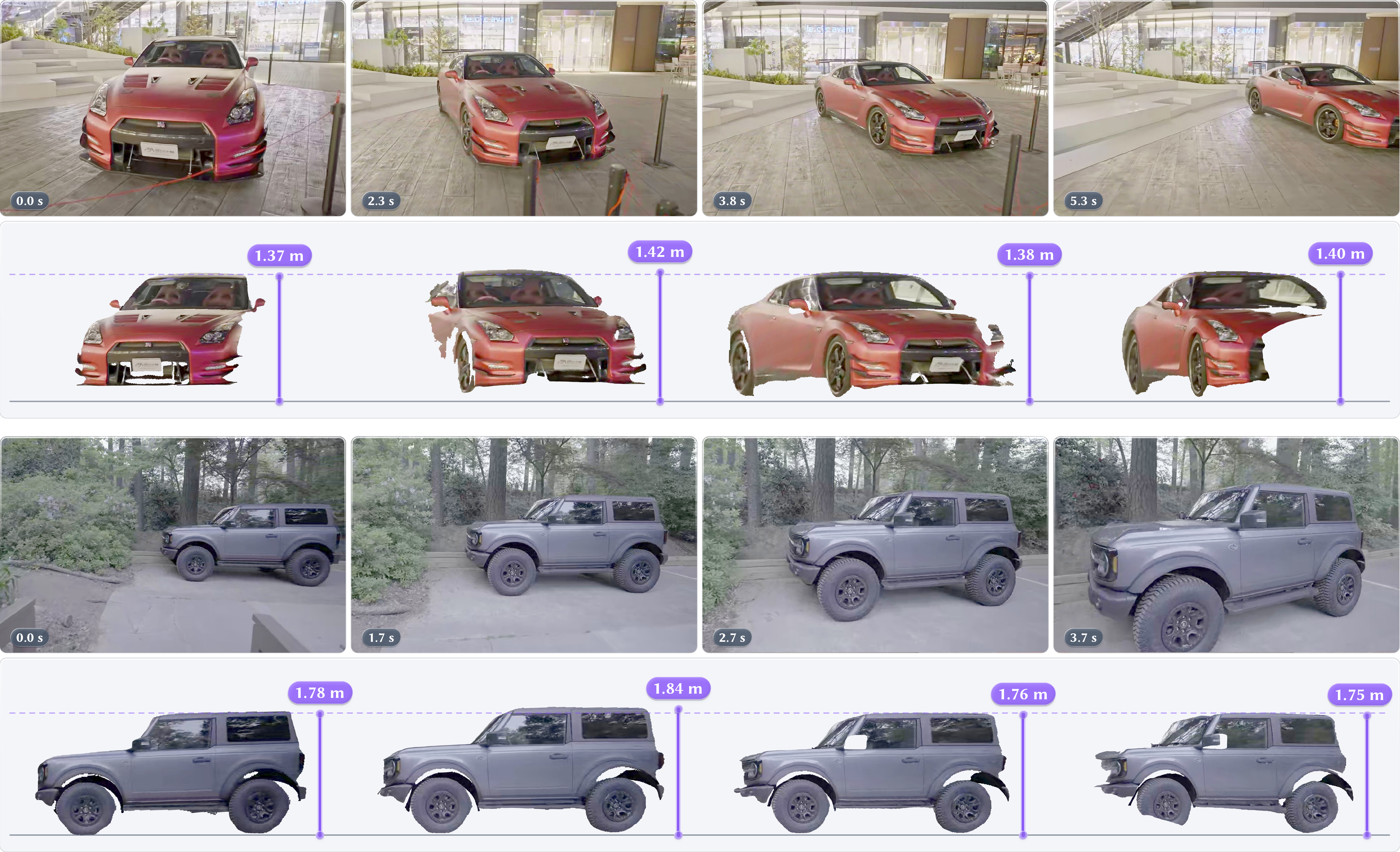}
  \caption{\textbf{Consistency across views.}
  Each row shows four frames of one Internet video, in which the camera moves around a parked car.
  \modelname{} predicts the metric points of each frame independently, so no scale or camera is shared between frames.
  Below the frames, we show the points of the car from each frame, standing upright on the ground plane fitted in that frame.
  All points in a row share one metric scale.
  The pills give the height of the car above the ground plane, and the dashed line marks their mean.
  The time in each frame is measured from the first frame of the row.}
  \label{fig:supp-view-consistency}
\end{figure*}

\begin{figure*}[t]
  \centering
  \includegraphics[width=\linewidth]{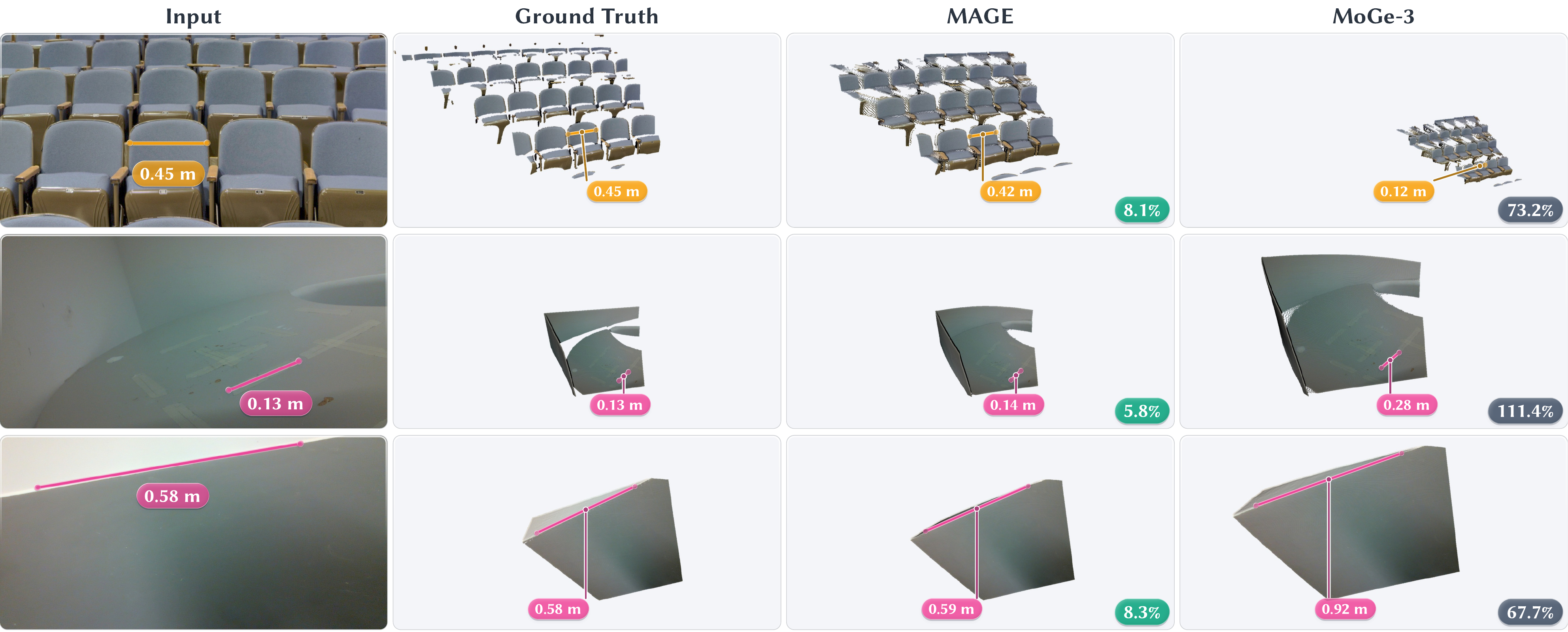}
  \caption{\textbf{Ambiguous sizes.}
  Each row shows an evaluation image with few size cues.
  We place one ruler on each input by hand and label it with its ground truth length.
  Each point cloud lifts the depth with the ground truth intrinsics, and all clouds in a row share one camera.
  The pills give the length of the ruler in each depth, and the pill at the bottom right gives the AbsRel on the full image.
  MoGe-3 shrinks the lecture hall and enlarges the nearly blank table and wall, while \modelname{} recovers their metric scale.}
  \label{fig:supp-illusions}
\end{figure*}

Metric scale matters whenever a reconstruction must interact with objects or scenes of known physical size.
A reconstruction that is correct only up to scale cannot tell how large an object is relative to a scene, or how large two separately reconstructed objects are relative to each other.
We show five applications where the metric scale from our agentic pipeline and \modelname{} makes this possible without manual rescaling.
We insert a 3D model into a scene at the size that \modelname{} estimates (\cref{app:app-insertion}), compose 3D models reconstructed from different images in one scene (\cref{app:app-objects}), and compose objects from different scenes into one target scene (\cref{app:app-scenes}).
We then reconstruct the same object from different images to test whether its estimated size stays consistent (\cref{app:app-consistency}).
Finally, we examine images with few size cues, where the scale of the scene is ambiguous (\cref{app:app-illusions}).

\subsection{Object insertion}
\label{app:app-insertion}
\cref{fig:supp-object-insertion} scales a 3D model by the metric size that \modelname{} estimates from a single image of it and inserts the model into a metric scene.
The inserted objects match the size of their surroundings without manual rescaling.
This is enabled by \modelname{}, which recovers metric scale where a reconstruction correct only up to scale would leave the model at an arbitrary size.

\subsection{Composing 3D objects in one scene}
\label{app:app-objects}
\cref{fig:supp-object-composition} composes objects reconstructed from separate images into one scene.
\modelname{} reconstructs each object from its own image, and we scale its 3D model to the estimated size.
We then place all objects in one scene, with large objects on the floor and small objects on furniture or countertops.
The objects have consistent sizes relative to each other and to the scene, so the compositions look like real arrangements without any manual resizing.
This shows that the metric scale of \modelname{} lets objects reconstructed independently be combined directly.

\subsection{Composing different scenes}
\label{app:app-scenes}
\cref{fig:supp-scene-composition} composes objects reconstructed from different images into one target scene.
Each object stands on the floor of the target scene at its own estimated size, and the objects look plausible next to each other and to the scene.
Our method makes this possible without any manual rescaling, because its metric depth labels put every image at the same physical scale.

\subsection{Consistency across images of the same object}
\label{app:app-consistency}
\cref{fig:supp-view-consistency} reconstructs the same object from several frames of an Internet video, where the camera moves around it.
\modelname{} predicts each frame independently, and we place the reconstructions side by side at one metric scale without aligning them.
The object keeps nearly the same height across viewpoints, so the metric scale of \modelname{} stays consistent as the view changes.

\subsection{Ambiguous sizes}
\label{app:app-illusions}
\cref{fig:supp-illusions} shows evaluation images with few size cues, such as repeated objects or nearly blank surfaces.
These images are extremely hard for metric depth estimation, because they contain almost no objects of known size.
MoGe-3 misjudges the scale of these scenes, while \modelname{} recovers their metric scale.

\makeatletter\let\includegraphics\arxiv@includegraphics\makeatother
\raggedbottom %
\section{Discussion}
\label{app:discussion}

\subsection{Limitations}
\label{app:limitations}
Our agent accepts $7.1\%$ of the monocular evaluation images and $18\%$ of the videos.
This is because most scenes lack enough accidental rulers with retrievable sizes, so their metric scale cannot be reliably labeled from the image alone.
The agent acts as a filter and accepts an image only when its posterior scale variance is below a threshold, so it selects the images that it can label reliably, which is what a training dataset needs.
It relies on the relative geometry from a depth model and estimates only the metric scale, but not the depth shift.
This matters only for classical relative depth models that predict depth up to an unknown shift, since modern models, including the ones we use, predict geometry without depth shift, as discussed in Sec.~3 of the main paper.
It also relies on the VLM and its knowledge of object sizes, so a wrong identification or size can mislead the estimate.
As VLMs become more capable, the advantage of our pipeline over a general harness becomes smaller: on the 40 images of \cref{tab:supp-agent-shared-base-model}, it reduces the AbsRel from $16.05\%$ to $6.14\%$ with Gemini 3.5 Flash and from $5.89\%$ to $5.12\%$ with GPT-6 Astra, suggesting that future VLMs may rely less on such a dedicated design.
Nevertheless, the broader approach of labeling data with an agent and distilling its labels into a feed-forward model remains applicable regardless of the agent design.

\subsection{Future work}
\label{app:future-work}
The data scaling experiment in \cref{app:data-scaling} suggests that labeling more videos with the same pipeline and curation would further improve \modelname{}.
We therefore plan to label a much larger and more diverse set of videos.
Future work could also look into agentic pipelines capable of correcting relative geometry and estimated cameras. This can be done when many accidental rulers are present, or by also considering other cues such as vanishing points under a Manhattan world assumption.

\end{document}